\documentclass[11pt]{article}
\usepackage[preprint]{acl}
\usepackage{microtype}
\usepackage{iftex}
\ifPDFTeX
  \usepackage[T1]{fontenc}
  \usepackage{times}
\else
  \usepackage[english]{babel}
  \babelfont{rm}[Extension=.otf, UprightFont=*-Regular,
    BoldFont=*-Bold, ItalicFont=*-Italic,
    BoldItalicFont=*-BoldItalic]{TeXGyreTermesX}
\fi
\usepackage{amsmath,amssymb,amsthm}
\usepackage{graphicx,booktabs,enumitem}
\newtheorem{lemma}{Lemma}
\newtheorem{proposition}{Proposition}
\hypersetup{
  pdftitle={Personalized Content Generation as Preference Distribution Completion},
  pdfauthor={Zhewei Li, Zhongzheng Wang, Jun Feng, Quanming Yao, Yuanhe Tian, Shuxin Zheng}
}

\title{Personalized Content Generation as\\Preference Distribution Completion}

\newcommand{\affilname}[2]{\textsuperscript{#1}#2}
\newcommand{\authormail}[1]{\href{mailto:#1}{\texttt{#1}}}
\author{%
  \textbf{Zhewei Li\textsuperscript{3,1,\textdagger}}\qquad
  \textbf{Zhongzheng Wang\textsuperscript{4,1,\textdagger}}\qquad
  \textbf{Jun Feng\textsuperscript{1}}\\[2pt]
  \textbf{Quanming Yao\textsuperscript{5}}\qquad
  \textbf{Yuanhe Tian\textsuperscript{1,2,}\begin{NoHyper}\thanks{\,Corresponding authors.}\end{NoHyper}}\qquad
  \textbf{Shuxin Zheng\textsuperscript{1,2,}\footnotemark[1]}\\[6pt]
  {\normalfont\affilname{1}{Zhongguancun Academy}\quad
   \affilname{2}{Zhongguancun Institute of Artificial Intelligence}}\\
  {\normalfont\affilname{3}{Tianjin University}\quad
   \affilname{4}{Harbin Institute of Technology}\quad
   \affilname{5}{Tsinghua University}}\\[5pt]
  {\normalfont\fontsize{10pt}{12pt}\selectfont
   \authormail{s-lizw25@bza.edu.cn}\qquad\authormail{s-wzz25@bza.edu.cn}}\\
  {\normalfont\fontsize{10pt}{12pt}\selectfont
   \authormail{tianyuanhe@zgci.ac.cn}\qquad\authormail{sz@bza.edu.cn}}%
}

\begin{document}

\maketitle
\begin{NoHyper}
  \renewcommand{\thefootnote}{\textdagger}
  \footnotetext{\,These authors contributed equally to this work.}
\end{NoHyper}

\begin{abstract}
    Personalized content generation is becoming increasingly important in modern generative systems. Existing approaches typically personalize provided prompts, instructions, or references; directly generating content from user behavior requires inferring preferences from limited observations. This makes it difficult to determine both what to generate and how generation probabilities should be distributed across interests. In this paper, we formulate the personalized content generation task as preference distribution completion. To this end, we develop a collaborative framework that draws on cross-user behavioral patterns to supplement sparse individual preferences. The framework combines source-distribution modeling with history-conditioned Riemannian flow matching, which together determine how probability mass is allocated in a semantic latent space.
    A decoder maps samples from the resulting distributions directly to content, without explicit user prompts.
    Experiments on short-video user interaction benchmarks, with textual descriptions as the generation targets, demonstrate the effectiveness of our approach.
\end{abstract}

\section{Introduction}
\label{sec:introduction}

\begin{figure*}[t]
    \centering
    \includegraphics[width=\textwidth]{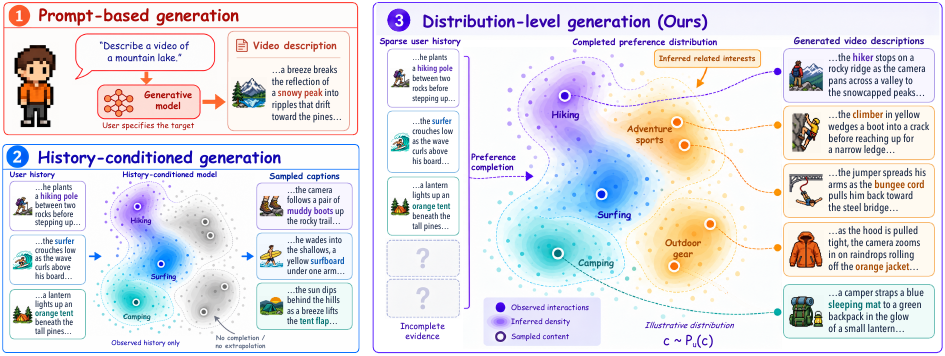}
    \caption{\textbf{Motivation and challenges of personalized content generation.} \textbf{(1)} Prompt-based generation produces content guided by explicit instructions or prompts. \textbf{(2)} History-conditioned generation personalizes outputs via observed interactions, but may remain concentrated around the observed preference evidence and fail to extrapolate to other potential interests. \textbf{(3)} Our distribution-level generation completes the user's preference distribution over sparse observations and samples content aligned with the inferred probability mass.}
    \label{fig:motivation}
\end{figure*}

Recent advances in generative modeling have opened up the possibility of creating content tailored to individual users, extending personalization from content selection to content creation~\citep{rombach2022latent,shen2024pmg,xu2025pigeon}. In contrast to generation guided by explicit predefined instructions or reference targets~\citep{li2024rewrite,xu2025drc}, a more natural and scalable paradigm is behavior-driven personalized content generation: given a user's interaction history, the system directly synthesizes content that aligns with the user's implicit tastes. A user's preferences can encompass multiple interests~\citep{li2019mind,cen2020comirec}, and reflecting their relative importance matters beyond merely covering a diverse set of topics~\citep{steck2018calibrated}. Accordingly, the fundamental objective shifts toward modeling a user's overall content preference distribution and generating content proportionally to that distribution, rather than producing only the single highest-scoring output or maximizing diversity alone, as illustrated in Figure~\ref{fig:motivation}.

Achieving this distributional alignment, however, poses a significant challenge, as it requires inferring the underlying preferences from a finite interaction history that provides only partial observations~\citep{zhang2026copersona,ni2026grasper}. Some interests may be weakly represented or entirely absent from the empirical interactions, while even the relative importance of the observed interests remains highly uncertain. Prior approaches address catalog recommendation~\citep{rajput2023tiger,wang2024eager,yang2023dreamrec}, request-conditioned personalization~\citep{salemi2024lamp,liu2025pplug,shi2025cfrag,zhang2025stylevector}, or preference-aligned creation~\citep{dang2025ppd,dunlop2025cdpo,patron2025rebeca}, but leave insufficiently examined the joint problem of inferring a user's overall content preference distribution from sparse interactions and generating content proportionally across diverse interests.

To address this problem, we formulate personalized content generation as preference distribution completion and theoretically analyze the conditions under which cross-user interactions can support this completion from finite observations. Building on this foundation, we develop a collaborative generative framework that integrates dual-view conditioned Riemannian flow matching \citep{lipman2023flow,chen2024riemannian} with source-distribution calibration, as illustrated in Figure~\ref{fig:framework_overview}. By decoupling preference modeling in a semantic latent space from content decoding, our approach leverages collaborative cross-user patterns to supplement sparse individual histories, jointly conditioning the transport dynamics. Source calibration then refines probability mass allocation over this semantic distribution, allowing personalized content to be sampled and decoded directly without explicit prompts or reranking. Extensive evaluations on two short-video benchmarks, combining quantitative distribution-level metrics and LLM-based assessments \citep{zheng2023judge}, demonstrate that our framework consistently outperforms baselines. Our contributions are summarized as follows:
\begin{itemize}[leftmargin=2.0em, itemsep=2pt, topsep=2pt]
    \item We formulate personalized content generation as preference distribution completion and provide a conditional analysis of how cross-user interactions can support completion from finite observations.
    \item We develop a collaborative generative framework that combines source-distribution modeling, dual-view conditioned Riemannian flow matching, and semantic decoding to generate personalized content directly.
    \item We evaluate the framework on short-video user interaction benchmarks, demonstrating consistent improvements over baselines across distribution-level metrics and LLM-based assessments, while ablation studies validate the contributions of core components.
\end{itemize}

\section{Related Work}
\label{sec:related_work}

\paragraph{Personalized Content Generation.}
Existing research has explored several ways to incorporate personal preferences into generation. Request-conditioned approaches customize outputs for a predefined query or target: LaMP retrieves relevant profile entries, PPlug encodes historical contexts, and StyleVector steers generation through personalized activation directions \citep{salemi2024lamp,liu2025pplug,zhang2025stylevector}. PMG, Pigeon, and DRC combine behavioral preferences with target content or multimodal instructions for visual synthesis \citep{shen2024pmg,xu2025pigeon,xu2025drc}, while CFRAG, ClusterRAG, and CoPersona leverage cross-user evidence to improve query-conditioned generation \citep{shi2025cfrag,nkhata2026clusterrag,zhang2026copersona}. Building on diffusion preference optimization \citep{wallace2024diffusion}, PPD and C-DPO align image generation and editing with individual preferences using pairwise feedback \citep{dang2025ppd,dunlop2025cdpo}. Beyond explicit prompts, REBECA learns ID- and rating-conditioned embedding distributions for image synthesis \citep{patron2025rebeca}. These request-conditioned methods require queries or references. Existing behavior-driven approaches enable content creation but fail to jointly complete under-observed interests and match their generation probabilities. In contrast, our approach leverages interaction histories and collaborative information for request-free generation, targeting the full multi-interest preference distribution rather than merely the relevance of individual outputs.

\paragraph{Multi-Interest and Distributional Preference Modeling.}
Capturing multifaceted preferences has been studied in recommendation and pluralistic preference modeling. Multi-interest frameworks represent heterogeneous user intents via multiple vectors \citep{li2019mind,cen2020comirec,xie2023remi}. Calibrated recommendation matches output proportions to historical interest distributions \citep{steck2018calibrated,abdollahpouri2020connection,feijer2025calibrated}, distinct from balancing relevance and diversity \citep{wilhelm2018practical}. Probabilistic approaches model latent preferences and sequential uncertainty from incomplete interactions \citep{liang2016modeling,liang2018variational,fan2022stosa}. Pluralistic frameworks study coverage, steerability, and population-level calibration \citep{sorensen2024roadmap}, while distributional approaches model utility or match reward distributions via optimal transport \citep{siththaranjan2024distributional,melnyk2024distributional}. However, multi-vector representations and utility distributions do not specify generative content distributions, and matching empirical history alone cannot recover interests absent from finite observations. In contrast, our approach infers a semantic content distribution from individual and collaborative information, recovering under-observed interests and allocating generation probabilities proportionally across them.

\section{Problem Formulation}
\label{sec:problem_formulation}

\subsection{Problem Setting}
\label{sec:problem_setting}

Let $P_u^*\in\mathcal{P}(\mathcal{X})$ denote user $u$'s unknown preference distribution on a measurable content space $(\mathcal{X},\mathcal{A})$. Omitting the unobserved exposure process, we assume user $u$'s finite positive history $H_u=(X_{u,1},\ldots,X_{u,n_u})$ satisfies \mbox{$X_{u,i}\mid P_u^*\stackrel{\mathrm{iid}}{\sim}P_u^*$}.
Given $H_u$ and cross-user interactions $\mathcal{D}$, we aim to learn a completion operator $Q_{\mathcal{D},H_u}=\widehat{\mathcal{C}}(\mathcal{D},H_u)$. Personalized content is then generated directly by sampling $\widehat{X}\sim Q_{\mathcal{D},H_u}$.

Crucially, matching a preference distribution ensures that generated content proportionally reflects the user's varied interests. Our objective differs from top-$k$ ranking because an ordering alone cannot uniquely determine a generative distribution, as we prove in Appendix~\ref{app:ranking}. It also goes beyond merely maximizing diversity, which does not guarantee alignment with underlying preferences.

\subsection{Collaborative Preference Completion}
\label{sec:collaborative_completion}

\paragraph{Cross-user information for completion.}
A finite history $H_u$ does not uniquely determine $P_u^*$: distinct distributions can match observed interactions while assigning different probability masses to unobserved regions (Appendix~\ref{app:non_identifiability}). As in collaborative filtering, agreement on observed items can help identify users whose other interactions may reveal user $u$'s unobserved preferences \citep{resnick1994grouplens}. More broadly, cross-user interactions can reveal shared preference structures linking users and content \citep{koren2009matrix}. This motivates using information shared across users to restrict plausible completions.

\paragraph{Theoretical justification.}
In Appendix~\ref{app:collaborative_error}, we provide a theoretical analysis detailing when cross-user interactions can support preference distribution estimation. Assuming that users share an underlying family of preference distributions satisfying a Hölder smoothness condition over a latent collaborative state, we prove that transferring preferences from localized neighbors bounds the estimation error. \textbf{Proposition~\ref{prop:collaborative_estimation}} establishes a finite-sample error bound for a local collaborative estimator, proving that the distributional approximation error is tightly controlled by the interplay between cross-user transfer bias and the effective reference sample size. This confirms that collaborative completion is theoretically viable when related users can be identified with sufficient precision.

\paragraph{Learning from finite interactions.}
While the local estimator establishes the statistical viability of collaborative completion, it does not directly yield a generalizable generative model. We therefore formulate a shared, distribution-valued mapping:
\begin{equation}
    \mathcal{C}_{\Theta}: (\mathcal{D},H_u)\longmapsto Q_{\Theta}(\,\cdot\mid H_u,\mathcal{D}) \in\mathcal{P}(\mathcal{X}),
    \label{eq:learned_completion_map}
\end{equation}
where $\Theta$ denotes parameters shared across all users. After training, $\widehat{\mathcal{C}}=\mathcal{C}_{\Theta}$ instantiates the operator,
yielding $Q_{\mathcal{D},H_u}=Q_{\Theta}(\,\cdot\mid H_u,\mathcal{D})$. Personalized content is then generated directly by sampling $\widehat{X}\sim Q_{\Theta}(\,\cdot\mid H_u,\mathcal{D})$. Independent draws reflect the learned distribution, incurring a finite Monte Carlo sampling error distinct from the distribution discrepancy with $P_u^*$ (see Appendix~\ref{app:generation_consistency}).

Although the true preference distribution $P_u^*$ is unavailable as an explicit label, the i.i.d.\ assumption provides a natural mechanism for sample-based evaluation. Any unseen interaction $X \sim P_u^*$ independent of $(H_u,\mathcal{D})$ yields an unbiased estimate $\mathbb{E}[f(X)\mid H_u,\mathcal{D}] =\int f\,\mathrm{d}P_u^*$ for any preference functional $f\in\mathcal{F}$.

\begin{figure*}[t]
    \centering
    \includegraphics[width=\linewidth]{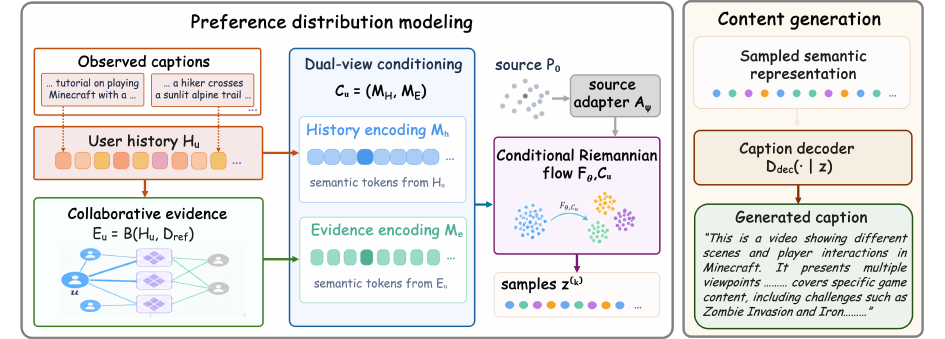}
    \caption{\textbf{Overview of our collaborative generative framework.}
    The framework combines source-distribution modeling with dual-view conditioned Riemannian flow matching to complete personalized preference distributions and generate user-preferred content.}
    \label{fig:framework_overview}
\end{figure*}

Consequently, finite interactions provide sample-level supervision for $P_u^*$ without complete distributional labels: splitting each user's history into conditioning sequences and target items\pagebreak[3] drives a tractable sample-based learning objective. Section~\ref{sec:method} details the realization of this framework.

\section{The Method}
\label{sec:method}

We propose a collaborative framework that combines source calibration with dual-view Riemannian flow matching, separating preference distribution modeling from content decoding (Figure~\ref{fig:framework_overview}). We model user preferences in a fixed semantic latent space and use Riemannian flow matching to learn a transport under a dual-view condition, where the user's observed history and supplementary evidence derived from cross-user interactions are encoded through separate pathways. We then calibrate the source distribution to rectify residual mismatch and refine probability mass allocation across preference modes. At inference, a frozen decoder maps samples from the personalized semantic distribution directly to video captions.

\subsection{Decoupled Preference Modeling and Content Generation}
\label{sec:decoupled_generation}

Decoupling preference modeling from content decoding to implement the completion rule in Equation~\eqref{eq:learned_completion_map}, let $R_{\theta,\psi}^{u}=R_{\theta,\psi}(\cdot\mid H_u,\mathcal{D})$ denote a personalized distribution over a semantic space $\mathcal{Z}$, and let $K_{\mathrm{dec}}(\cdot\mid z)=\delta_{D_{\mathrm{dec}}(z)}(\cdot)$ denote the distribution induced by a fixed deterministic caption decoder $D_{\mathrm{dec}}:\mathcal{Z}\to\mathcal{X}$. For $A\in\mathcal{A}$, the resulting content distribution is
\begin{equation}
  Q_{\Theta}(A\,\vert\,H_u,\mathcal{D})
  =\int_{\mathcal{Z}} K_{\mathrm{dec}}(A\,\vert\,z)\,
   R_{\theta,\psi}^{u}(\mathrm{d}z).
  \label{eq:method_content_distribution}
\end{equation}
Here $\Theta=(\theta,\psi)$, where $\theta$ parameterizes the dual-view transport and its conditioning networks, and $\psi$ parameterizes the source adapter. Together, they define the semantic sampling distribution.

We instantiate the semantic space as the unit hypersphere $\mathcal{Z}=\mathbb{S}^{d-1}$ via a frozen, $\ell_2$-normalized CLIP text encoder $e: \mathcal{X} \to \mathbb{S}^{d-1}$ \citep{radford2021learning,yang2022chineseclip}. This normalization defines the spherical geometry for conditional transport and induces the target semantic distribution $P_u^{\mathcal{Z}}=e_{\#}P_u^*$, for which encoded held-out interactions $e(Y_{u,j}) \sim P_u^{\mathcal{Z}}$ directly provide sample-level supervision. Conversely, we implement $K_{\mathrm{dec}}$ as a frozen, user-shared caption decoder \citep{qwen2026qwen35} conditioned solely on sampled spherical coordinates rather than interaction histories, isolating personalization entirely within the learned semantic distribution (see Appendix~\ref{app:decoder_validation} for backbone details and counterfactual cycle-consistency checks).

\subsection{Dual-view Riemannian Flow Matching}
\label{sec:dual_view_rfm}

We learn a conditional transport in the fixed semantic space $\mathcal{Z}$ using separate pathways for observed history and interaction-derived evidence. Following Section~\ref{sec:collaborative_completion}, each training episode uses a masked-set split of a user's interactions into a visible history $H_u$ (supplying observed preference evidence) and held-out targets $Y_{u,1},\ldots,Y_{u,\ell_u}$, whose encodings $z_{u,j}=e(Y_{u,j})$ supervise the transport.

\paragraph{Interaction-based evidence.}

We obtain collaborative evidence via a frozen retriever $E_u=B(H_u;\mathcal{D}_{\mathrm{ref}})$ over reference interactions $\mathcal{D}_{\mathrm{ref}}\subset\mathcal{D}$. Specifically, we learn item representations on the reference interaction graph with XSimGCL~\citep{yu2024xsimgcl} and partition items into behavioral groups. We identify neighbors by the overlap in behavioral groups between $H_u$ and reference users' histories, operationalizing the local reference neighborhood condition in Eq.~\eqref{eq:local_reference_weights}. The matched neighbors' remaining interactions supply candidate captions. Graph embeddings serve only for retrieval. The generator uses fixed semantic encodings $e(E_u)$ for additional conditioning without treating retrieved captions as positive feedback. With $H_u$ as the sole query, unseen users need neither graph nodes nor pretrained graph embeddings.

\paragraph{Dual-view conditioning.}
We encode observed history and retrieved collaborative evidence via separate set encoders, yielding $M_H=\operatorname{Enc}_{\theta}^{H}(e(H_u))$ and $M_E=\operatorname{Enc}_{\theta}^{E}(e(E_u))$, where $e$ independently encodes each caption and the evidence encoder ignores padded positions. The two memories form the condition $C_u=(M_H,M_E)$. Each flow block attends to both memories through separate cross-attention modules \citep{vaswani2017attention}. Given the hidden state $h^{(b)}$ at block $b$, their outputs are combined as
\begin{equation}
    c^{(b)}=\sum_{V\in\{H,E\}}\omega_V^{(b)}\operatorname{Attn}_{V}^{(b)}(h^{(b)},M_V),
    \label{eq:method_view_fusion}
\end{equation}
where $(\omega_H^{(b)},\omega_E^{(b)})$ are produced by a softmax gate conditioned on $h^{(b)}$. The memories remain fixed along each trajectory, while the gate balances both views as the flow state evolves.

\paragraph{Conditional flow matching.}

We train the transport via Riemannian flow matching~\citep{lipman2023flow,chen2024riemannian}, parameterizing the velocity field by projecting the ambient network output onto the tangent space at $z$:
\begin{equation}
    v_{\theta}(t,z;C_u)=\Pi_z \widetilde v_{\theta}(t,z;C_u),
    \label{eq:method_tangent_field}
\end{equation}
where $\Pi_z=I-zz^{\top}$ ensures $v_{\theta}(t,z;C_u)\in T_z\mathbb{S}^{d-1}$ throughout the transport.

Let $P_0$ be a fixed population source distribution on $\mathcal{Z}$ constructed from training semantic representations. Under each user's condition $C_u$, we pair source samples $r\sim P_0$ with masked targets $z_1\in\{z_{u,j}\}$ via minimum-cost spherical assignment~\citep{pooladian2023multisample}, using each target exactly once. Along each spherical geodesic $\gamma_t:=\gamma_t(r,z_1)$, we regress $v_{\theta}$ directly toward the analytical target velocity $v_t^{\star}=\partial_t\gamma_t$ in expectation over $t$, pairs $(r,z_1)$, and $C_u$:
\begin{equation}
    \mathcal{L}_{\mathrm{RFM}}(\theta) = \mathbb{E}\big[\|v_{\theta}(t,\gamma_t;C_u) - v_t^{\star}\|_2^2\big].
    \label{eq:method_rfm_objective}
\end{equation}
To retain predictive historical cues during transport learning, we jointly optimize the condition representations via an auxiliary multi-positive context InfoNCE loss $\mathcal{L}_{\mathrm{ctx}}$~\citep{oord2018representation}:
\begin{equation}
    \mathcal{L}_{\mathrm{transport}} = \mathcal{L}_{\mathrm{RFM}}(\theta) + \lambda_{\mathrm{ctx}} \mathcal{L}_{\mathrm{ctx}}.
    \label{eq:method_transport_objective}
\end{equation}
Integrating $\dot{z}_t = v_{\theta}(t, z_t; C_u)$ from $t=0$ to $1$ yields the endpoint map $F_{\theta, C_u}$, defining the uncalibrated semantic pushforward $R_{\theta, u}^{(0)} = (F_{\theta, C_u})_{\#} P_0$.

\subsection{Conditional Source Calibration}
\label{sec:conditional_source_calibration}

We calibrate the source distribution of the frozen transport to reduce residual mismatch between the generated endpoints and the user's preference samples without disturbing the learned flow dynamics. We parameterize the source adapter $A_{\psi}$ via a constrained tangent displacement followed by the spherical exponential map:
\begin{equation}
  A_{\psi}(r;C_u)=\operatorname{Exp}_{r}\bigl(\delta_{\psi}(r;C_u)\bigr),\; \|\delta_{\psi}\|_2\le\rho,
  \label{eq:method_source_adapter}
\end{equation}
where an MLP predicts $\delta_{\psi}$ conditioned on $C_u$ and initialized to zero, preserving an exact identity mapping at initialization. This adapter induces the conditional source $q_{\psi}(\cdot \mid C_u) = (A_{\psi}(\cdot; C_u))_{\#} P_0$, yielding the calibrated semantic distribution $R_{\theta, \psi} = (F_{\theta, C_u})_{\#} q_{\psi}$.

For each user, we draw $K$ samples $r_{u,k}\sim P_0$ and obtain endpoints $g_{u,k}=F_{\theta,C_u}(A_{\psi}(r_{u,k};C_u))$. Given masked targets $\{z_{u,j}\}_{j=1}^{\ell_u}$, we minimize
\begin{equation}
  \mathcal{L}_{\mathrm{source}}\!=\!\mathbb{E}[\widehat{\mathcal{L}}_{\mathrm{E},\!u}\!+\!\lambda_{\mathrm{cov}}\widehat{\mathcal{L}}_{\mathrm{cov},\!u}\!+\!\lambda_{\mathrm{move}}\widehat{\mathcal{L}}_{\mathrm{move},\!u}].
  \label{eq:method_source_objective}
\end{equation}
We compute the energy score $\widehat{\mathcal{L}}_{\mathrm{E},u}$~\citep{gneiting2007proper} as the mean chordal distance between endpoints and targets minus half the mean distance between endpoint pairs with $k\neq k'$. To penalize poorly covered targets, we average the angular distance from each target to its nearest endpoint ($\widehat{\mathcal{L}}_{\mathrm{cov},u}$). We regularize source displacement using the mean squared norm of $\delta_\psi$ ($\widehat{\mathcal{L}}_{\mathrm{move},u}$). Appendix~\ref{app:source_calibration_objective} gives all three formulas. We update only $\psi$ by backpropagating directly through the numerical ODE solver.

\begin{table*}[!t]
\centering
\footnotesize
\setlength{\tabcolsep}{4.5pt}
\renewcommand{\arraystretch}{1.00}

\begin{tabular*}{\linewidth}{@{\extracolsep{\fill}}lcccccc@{}}
\toprule
Method
& HN
& TB $\uparrow$
& Cov. $\downarrow$
& FMC $\uparrow$
& ES $\downarrow$
& $\mathrm{MMD}^{2}$-U $\downarrow$ \\
\midrule

\multicolumn{7}{@{}l}{\textit{Dataset: RecIF}} \\
Task-only~\citep{qwen2026qwen35} & 0.710 & 0.567 & 0.963 & 0.105 & 0.674 & 0.073 \\
Full-history~\citep{qwen2026qwen35} & 0.774 & 0.661 & 0.841 & 0.362 & 0.602 & 0.054 \\
LaMP-IPA~\citep{salemi2024lamp} & 0.776 & 0.655 & 0.848 & 0.317 & 0.624 & 0.071 \\
PPlug~\citep{liu2025pplug} & 0.757 & 0.722 & 0.755 & 0.601 & 0.491 & 0.003 \\
CFRAG~\citep{shi2025cfrag} & 0.776 & 0.668 & 0.832 & 0.354 & 0.583 & 0.034 \\
ClusterRAG~\citep{nkhata2026clusterrag} & 0.768 & 0.639 & 0.870 & 0.279 & 0.657 & 0.103 \\
Conditional spherical mixture & 0.814 & 0.713 & 0.769 & 0.521 & 0.499 & 0.002 \\ 

{\textbf{Ours}} & 0.758 & \textbf{0.755} & \textbf{0.706} & \textbf{0.691} & \textbf{0.478} & {\textbf{0.001}} \\

\midrule

\multicolumn{7}{@{}l}{\textit{Dataset: MicroLens-100K}} \\
Task-only~\citep{qwen2026qwen35} & 0.478 & 0.465 & 1.085 & 0.012 & 0.757 & 0.291 \\
Full-history~\citep{qwen2026qwen35} & 0.538 & 0.531 & 1.006 & 0.075 & 0.699 & 0.231 \\
LaMP-IPA~\citep{salemi2024lamp} & 0.543 & 0.535 & 1.001 & 0.088 & 0.698 & 0.230 \\
PPlug~\citep{liu2025pplug} & 0.635 & 0.704 & 0.777 & 0.545 & 0.517 & 0.029 \\
CFRAG~\citep{shi2025cfrag} & 0.664 & 0.543 & 0.990 & 0.109 & 0.714 & 0.240 \\
ClusterRAG~\citep{nkhata2026clusterrag} & 0.584 & 0.539 & 0.995 & 0.128 & 0.733 & 0.263 \\
Conditional spherical mixture & 0.657 & 0.698 & 0.787 & 0.474 & 0.510 & 0.018 \\ 

{\textbf{Ours}} & 0.618 & \textbf{0.729} & \textbf{0.746} & \textbf{0.632} & \textbf{0.500} & {\textbf{0.011}} \\

\bottomrule
\end{tabular*}
\caption{\textbf{Quantitative evaluation.} History-nearest (HN) measures historical replication. Target-best (TB), Coverage (Cov.), and Future-mode coverage (FMC) assess alignment with held-out targets and their modes. Energy score (ES) and $\mathrm{MMD}^{2}$-U measure distributional discrepancy. Arrows indicate preferred directions.}
\label{tab:main_results}
\end{table*}

\subsection{Training and Direct Generation}
\label{sec:training_direct_generation}

We first train the condition encoders and velocity field with $\mathcal{L}_{\mathrm{transport}}$, then freeze both and train the source adapter with $\mathcal{L}_{\mathrm{source}}$. The content encoder and caption decoder remain frozen throughout.

At inference, we compute $C_u$ once from the full history $H_u$ and retrieved evidence $E_u$, then sample
\begin{equation}
    r \sim P_0 \;\xrightarrow{\;A_{\psi}\;} \; \tilde{r} \;\xrightarrow{\;F_{\theta, C_u}\;} \; z \;\xrightarrow{\;D_{\mathrm{dec}}\;} \; \widehat{X},
    \label{eq:method_direct_generation}
\end{equation}
where $D_{\mathrm{dec}}$ uses deterministic greedy decoding. This yields samples from $Q_{\Theta}(\cdot \mid H_u, \mathcal{D}) = (D_{\mathrm{dec}} \circ F_{\theta, C_u} \circ A_{\psi})_{\#} P_0$ without user prompts or catalog reranking.

\section{Experimental Results}
\label{sec:experiments}

\subsection{Experimental Settings}
\label{sec:experimental_settings}

\paragraph{Datasets.}
We conduct experiments on the short-video domain of RecIF \citep{onerec2025openonerec} and MicroLens-100K \citep{ni2025microlens}, using video captions as the generation targets. RecIF contains short-video interactions with multiple behavioral signals and dense captions. We treat long views, likes, follows, and forwards as positive interactions. MicroLens-100K contains comment-derived implicit feedback, with video captions obtained from LLMPopcorn \citep{fu2026llmpopcorn}. Detailed dataset statistics are summarized in Appendix~\ref{app:dataset_details} (Table~\ref{tab:dataset_statistics}). We split users into train, validation, and test sets (8:1:1). Model training and collaborative reference construction use training users only.

\begin{table*}[!t]
\centering
\footnotesize
\setlength{\tabcolsep}{4.5pt}
\renewcommand{\arraystretch}{1.00}
\begin{tabular*}{\linewidth}{@{\extracolsep{\fill}}lcccc@{\extracolsep{\fill}\hspace{1.6em}}cccc@{}}
\toprule
& \multicolumn{4}{c}{\textbf{RecIF}\hspace{0.85em}} & \multicolumn{4}{c}{\textbf{MicroLens-100K}}\\
\cmidrule(lr{1.25em}){2-5}\cmidrule(lr){6-9}
\raisebox{1.5ex}[0pt][0pt]{\textbf{Ours} \textit{vs.} Baseline}
& WR $\uparrow$ & $\Delta$BM $\uparrow$ & $\Delta$VC $\uparrow$ & $\Delta$IVC $\uparrow$
& WR $\uparrow$ & $\Delta$BM $\uparrow$ & $\Delta$VC $\uparrow$ & $\Delta$IVC $\uparrow$\\
\midrule
Task-only & $99.8$ & $+1.37$ & $+51.8$ & $+23.0$ & $96.7$ & $+1.23$ & $+44.0$ & $+40.4$ \\
Full-history & $67.4$ & $+0.38$ & $+18.5$ & $+12.4$ & $84.8$ & $+0.94$ & $+39.1$ & $+36.8$ \\
LaMP-IPA & $76.3$ & $+0.53$ & $+22.9$ & $+15.6$ & $82.5$ & $+0.86$ & $+35.4$ & $+32.8$ \\
PPlug & $63.3$ & $+0.17$ & $+\phantom{0}7.9$ & $+\phantom{0}7.8$ & $60.7$ & $+0.28$ & $+15.4$ & $+15.3$ \\
CFRAG & $68.2$ & $+0.42$ & $+18.8$ & $+12.9$ & $84.5$ & $+0.99$ & $+40.8$ & $+37.9$ \\
ClusterRAG & $83.3$ & $+0.67$ & $+26.8$ & $+16.6$ & $79.1$ & $+0.99$ & $+38.6$ & $+35.8$ \\
Conditional spherical mixture & $64.6$ & $+0.29$ & $+12.3$ & $+12.4$ & $63.4$ & $+0.44$ & $+22.8$ & $+23.5$ \\
\bottomrule
\end{tabular*}
\caption{\textbf{Set-level LLM evaluation.} Each value is the arithmetic mean across five judges.
Q1 measures overall preference by win rate \mbox{(WR, \%)}. Q2 measures target-level support by best-match (BM, 0--3) and valid coverage (VC). Q3 measures incremental valid coverage (IVC) for weakly observed or unseen interests.
$\Delta$ denotes our score minus the baseline's, in percentage points for VC and IVC.}
\label{tab:llm_judge_results}
\end{table*}

\paragraph{Implementation details.}
We use a frozen Chinese-CLIP encoder \citep{yang2022chineseclip} and a frozen Qwen3.5-9B decoder \citep{qwen2026qwen35}. Our XSimGCL-based retriever \citep{yu2024xsimgcl} selects up to eight evidence items per user. Further details are provided in Appendix~\ref{app:implementation_details}.

\paragraph{Baselines.}
We compare our approach with Qwen3.5-based Task-only and Full-history baselines \citep{qwen2026qwen35}, task-adapted LaMP-IPA \citep{salemi2024lamp}, PPlug \citep{liu2025pplug}, CFRAG \citep{shi2025cfrag}, and ClusterRAG \citep{nkhata2026clusterrag}, as well as a Conditional spherical mixture baseline with von Mises--Fisher components \citep{banerjee2005clustering} (Appendix~\ref{app:implementation_details}).

\paragraph{Evaluation.}
For each test user $u$, we partition interactions into observed history $H_u$ and held-out positive targets $T_u$. We evaluate the generated caption sets $G_u=(\widehat{X}_{u,k})_{k=1}^{K}$ ($K=64$) from three complementary perspectives.

\noindent\makebox[1em][l]{\textbullet}\textbf{Quantitative semantic metrics.}
In the normalized semantic space, we assess historical replication, alignment with held-out targets and their modes, and set-level distributional agreement (Table~\ref{tab:main_results}). Appendix~\ref{app:evaluation_metrics} defines the metrics.

\noindent\makebox[1em][l]{\textbullet}\textbf{LLM-based assessment.}
We use LLM judges \citep{zheng2023judge} to assess overall preference alignment~(\textbf{Q1}), target-level support and generation quality~(\textbf{Q2}), and incremental completion beyond observed history~(\textbf{Q3}). To reduce single-judge bias, we average scores from GPT-5.6 Sol, Gemini 3.8 Flash, GLM-5.3-Flash, Gemma~4~31B, and Qwen3.8-27B (Appendices~\ref{app:llm_protocol_details} and~\ref{app:llm_metrics_definition}).

\noindent\makebox[1em][l]{\textbullet}\textbf{Human evaluation.}
Three annotators independently compare our caption sets with PPlug's for 50 randomly sampled test users per dataset, assessing overall preference, interest coverage, and probability allocation (Appendix~\ref{app:human_protocol}).

\begin{table}[!t]
\centering
\footnotesize
\setlength{\tabcolsep}{1pt}
\renewcommand{\arraystretch}{1.0}
\setlength{\aboverulesep}{1.2pt}
\setlength{\belowrulesep}{1.7pt}
\begin{tabular*}{\linewidth}{@{\extracolsep{\fill}}lcccccc@{}}
\toprule
& \multicolumn{3}{c}{\textbf{RecIF}} & \multicolumn{3}{c}{\textbf{MicroLens-100K}} \\
\cmidrule(lr){2-4}\cmidrule(lr){5-7}
\raisebox{1.4ex}[0pt][0pt]{\textbf{Metric}} & Overall & Cov. & Alloc. & Overall & Cov. & Alloc. \\
\midrule
Human WR $\uparrow$ & 72\% & 86\% & 88\% & 64\% & 76\% & 78\% \\
LLM WR $\uparrow$ & 68\% & 76\% & 76\% & 68\% & 74\% & 74\% \\
Agreement $\uparrow$ & 76\% & 74\% & 80\% & 76\% & 82\% & 80\% \\
\bottomrule
\end{tabular*}
\caption{\textbf{Human evaluation and human--LLM agreement (\%).}
Win rates vs.\ PPlug and agreement use per-user majorities (3 annotators, 5 LLMs) for overall preference, interest coverage, and probability allocation.}
\label{tab:human_evaluation}
\end{table}

\begin{table*}[!t]
\centering
\footnotesize
\setlength{\tabcolsep}{4.5pt}
\renewcommand{\arraystretch}{1.00}
\begin{tabular*}{\linewidth}{@{\extracolsep{\fill}}lcccccc@{}}
\toprule
Variant & HN & TB $\uparrow$ & Cov. $\downarrow$ & FMC $\uparrow$ & ES $\downarrow$ & $\mathrm{MMD}^{2}$-U $\downarrow$ \\
\midrule
\multicolumn{7}{@{}l}{\textit{Dataset: RecIF}} \\
Semantic view RFM & 0.740 & 0.738 & 0.726 & 0.643 & 0.481 & 0.00146 \\
Dual-view Euclidean FM & 0.749 & 0.724 & 0.743 & 0.600 & 0.479 & 0.00170 \\
Dual-view RFM & 0.745 & 0.745 & 0.722 & 0.670 & 0.479 & 0.00136 \\
\textbf{Dual-view RFM + Calibration} & 0.758 & \textbf{0.755} & \textbf{0.706} & \textbf{0.691} & \textbf{0.478} & \textbf{0.00112} \\
\midrule
\multicolumn{7}{@{}l}{\textit{Dataset: MicroLens-100K}} \\
Semantic view RFM & 0.609 & 0.721 & 0.758 & 0.580 & 0.506 & 0.01249 \\
Dual-view Euclidean FM & 0.581 & 0.713 & 0.765 & 0.557 & \textbf{0.500} & 0.01637 \\
Dual-view RFM & 0.617 & 0.725 & 0.748 & 0.620 & 0.505 & 0.01227 \\
\textbf{Dual-view RFM + Calibration} & 0.618 & \textbf{0.729} & \textbf{0.746} & \textbf{0.632} & \textbf{0.500} & \textbf{0.01133} \\
\bottomrule
\end{tabular*}
\caption{\textbf{Ablation of collaborative evidence, transport geometry, and source calibration.}}
\label{tab:ablation}
\end{table*}

\subsection{Main Results}
\label{sec:main_results}

\paragraph{Quantitative evaluation.}
As shown in Table~\ref{tab:main_results}, our method outperforms all baselines in target alignment and mode coverage across both datasets. Higher TB and lower Cov. indicate closer semantic matches between held-out targets and generated captions. Compared with PPlug, the strongest baseline in FMC, our method covers a broader range of distinct user interests while exhibiting comparable or lower similarity to historical interactions (HN), suggesting that the coverage gains extend beyond reproducing historical patterns.

Moreover, lower energy scores and $\mathrm{MMD}^{2}$-U indicate closer alignment between the generated and held-out preference distributions, suggesting that the expanded interest coverage is unlikely to result from indiscriminate sample dispersion alone. These findings remain consistent when we re-encode the same generated and held-out captions with BGE-M3 \citep{chen2024m3} and Qwen3-Embedding-8B \citep{zhang2025qwen3embedding}, with our method outperforming all baselines in target alignment, mode coverage, and distributional agreement across both datasets (Appendix~\ref{app:independent_embedding_evaluation}).

\paragraph{LLM-based evaluation.}
As shown in Table~\ref{tab:llm_judge_results}, our method achieves a higher average win rate (WR) than each baseline in pairwise comparisons of overall preference (Q1) on both datasets (see Appendix~\ref{app:individual_llm_judges} for per-judge results). Higher best-match scores and valid coverage (Q2) further indicate that our method provides closer semantic matches and covers a larger proportion of held-out targets with high-quality generations.

More importantly, these improvements persist for interests weakly represented or absent in the observed history (Q3). Our method achieves higher incremental valid coverage than all baselines across both datasets. Even against PPlug, the improvement in valid coverage on these targets is comparable to that over the full target set. These findings support our hypothesis that leveraging cross-user collaborative patterns helps infer preferences beyond individual observations.

\paragraph{Human evaluation.}
Human annotators consistently prefer our caption sets over PPlug's across both datasets, particularly in interest coverage and probability allocation (Table~\ref{tab:human_evaluation}). The agreement between human and LLM majority votes across these three dimensions further supports the reliability of the corresponding LLM judgments.

\paragraph{Case study.}
Figure~\ref{fig:case_study} (Appendix~\ref{app:case_study}) illustrates both interest coverage and probability allocation. Our model captures two interests missed by PPlug and more closely matches the share of gaming in the user's held-out interactions.

\begin{figure}[!b]
    \centering
    \includegraphics[width=\linewidth]{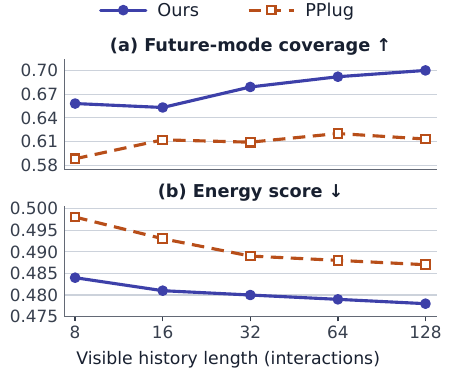}
    \caption{\textbf{Effect of visible history length on a \mbox{RecIF} subset.} Each point is a mean at the indicated history length. The horizontal axis uses a base-2 log scale. Both vertical axes start above zero.}
    \label{fig:history_length}
\end{figure}

\subsection{Ablation Study}
\label{sec:ablation}

We use Dual-view RFM without source calibration as the common reference in Table~\ref{tab:ablation}. Each comparison varies one design choice while holding the other two fixed.

\paragraph{Effect of collaborative evidence.}
Incorporating collaborative evidence improves FMC across both datasets, indicating broader coverage of held-out preference modes.
Compared with randomly selected reference items, retrieved evidence exhibits stronger alignment with held-out targets, including interests weakly represented or absent in the visible history (Appendix~\ref{app:collaborative_evidence}, Table~\ref{tab:collaborative_evidence}).
Together, these findings suggest that collaborative evidence provides complementary preference information, helping the model capture interests that are difficult to infer from individual histories alone.

\paragraph{Effect of spherical geometry.}
Dual-view Euclidean FM retains the same conditioning architecture but replaces spherical geodesics with linear interpolation in Euclidean space \citep{lipman2023flow}, normalizing the final representations before decoding.
Spherical transport consistently improves TB, Cov., FMC, and $\mathrm{MMD}^{2}$-U across both datasets.
These results suggest that respecting the spherical geometry of normalized semantic representations facilitates preference completion.

\paragraph{Effect of source calibration.}
With the transport and conditioning encoders frozen, optimizing only the source adapter further reduces energy scores and $\mathrm{MMD}^{2}$-U while improving FMC across both datasets.
These improvements are statistically significant (Appendix~\ref{app:calibration_gains}, Table~\ref{tab:calibration_significance}), suggesting that redistributing source probability mass alone effectively reduces residual distributional mismatch.

\paragraph{Effect of history length.}
To assess robustness under sparse observations, we vary the visible history length on a RecIF subset (Figure~\ref{fig:history_length}, with full results in Appendix~\ref{app:history_length}).
Across all evaluated lengths, our model outperforms PPlug in target alignment, FMC, ES, and $\mathrm{MMD}^{2}$-U.
Notably, these gains persist even with the shortest histories, complementing our results on MicroLens-100K (Table~\ref{tab:main_results}), where users naturally have shorter interaction histories, and further supporting our framework's effectiveness under limited observations.

\section{Conclusion}

We formulated personalized content generation as preference distribution completion and provided a conditional analysis of how cross-user behavioral patterns can support this completion from finite observations. To operationalize this principle, we introduced a collaborative generative framework that integrates dual-view conditioned Riemannian flow matching with source-distribution calibration. This architecture allows the model to infer and directly sample from a continuous semantic preference distribution. Extensive evaluations via quantitative metrics and a multi-model LLM panel demonstrate that our approach consistently outperforms baselines.

\section*{Limitations}

In Section~\ref{sec:problem_setting}, we treat each user's positive interactions as i.i.d.\ samples from a fixed preference distribution and omit the unobserved exposure process. In practice, observed interactions may be influenced by historical exposure policies, and user preferences may evolve over time. Incorporating exposure information and modeling temporal preference dynamics are natural directions for future work.

We formulate preference distribution completion over a general content space and decouple preference modeling from content decoding. Our empirical evaluation focuses on personalized video caption generation using two short-video interaction benchmarks. Whether the observed improvements extend to direct video generation and how users respond to generated content in real-world online settings remain open questions.

\section*{Ethical Considerations}

We conduct our experiments on two publicly available short-video interaction datasets, RecIF and MicroLens-100K. We use user interaction histories solely for research on personalized content generation.

Three graduate students voluntarily participated in the human evaluation. All annotators agreed to the use of their judgments for research purposes. No personally identifiable or sensitive information about the annotators was recorded.

Personalized content generation may inadvertently reinforce existing preferences or reveal sensitive interests through behavioral patterns. Practical applications should therefore incorporate appropriate privacy safeguards and provide users with control over personalization.

\bibliography{references}

\appendix
\twocolumn[{%
  \begin{minipage}{\textwidth}
    \section{Case Study}
    \label{app:case_study}
    \centering
    \captionsetup{type=figure}
    \includegraphics[width=\linewidth]{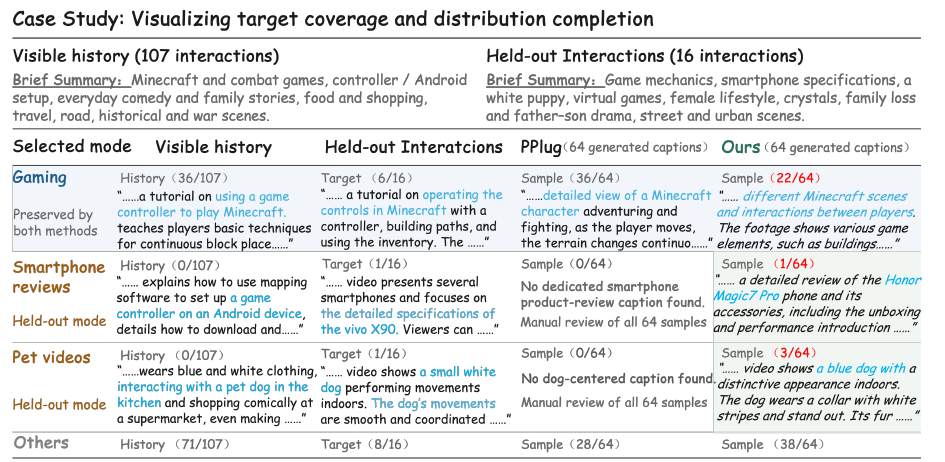}
    \caption{\textbf{Case study of distributional completion.}}
    \label{fig:case_study}\par\medskip
  \end{minipage}%
}]

Figure~\ref{fig:case_study} illustrates preference distribution completion for a user with a dense interaction history. Sample counts reveal differences not only in which modes are covered, but in how samples are distributed across them. Both methods preserve the prominent historical mode, \textit{Gaming}, but PPlug allocates 36/64 samples (56.3\%) to it. In contrast, our approach generates 22 gaming captions (34.4\%), closely matching proportions in both visible history (36/107, 33.6\%) and held-out interactions (6/16, 37.5\%). Beyond gaming, our approach produces captions in two target-supported modes, \textit{Smartphone reviews} (1/64) and \textit{Pet videos} (3/64), whereas neither appears among PPlug's 64 samples. Each accounts for 1/16 held-out interactions. These observations confirm two aspects of distributional completion: covering missing interests backed by held-out feedback and more accurately matching empirical distributions across modes, rather than merely increasing topical diversity.

\section{Ranking Does Not Determine a Generative Distribution}
\label{app:ranking}

To formalize why an item ranking alone cannot determine a personalized generative model, we formulate the relationship between continuous preference distributions and rankings as a mapping and show that this mapping is non-injective (many-to-one).

Let $\mathcal{X} = \{x_1, x_2, \dots, x_n\}$ be a finite content space with $n \ge 2$. Let $\Delta(\mathcal{X})$ denote the standard probability simplex of distributions over $\mathcal{X}$:
\begin{equation}
  \begin{aligned}
    \Delta(\mathcal{X}) &= \Big\{P \in \mathbb{R}^n \;\Big|\;
         \sum_{i=1}^n P(x_i) = 1,\\
      &\qquad\quad P(x_i)\ge 0,\;\forall i\Big\}.
  \end{aligned}
\end{equation}
A distribution $P \in \Delta(\mathcal{X})$ induces a strict ranking $R$ (a permutation of $\mathcal{X}$) if its probability masses satisfy the chain of inequalities:
\begin{equation}
    P(x_{i_1}) > P(x_{i_2}) > \dots > P(x_{i_n}),
\end{equation}
where $(i_1, i_2, \dots, i_n)$ denotes an ordered permutation of $\{1, 2, \dots, n\}$.

Let $\mathcal{R}$ be the set of all $n!$ strict rankings over $\mathcal{X}$, and let $f: \Delta(\mathcal{X}) \to \mathcal{R}$ denote the mapping that associates each non-degenerate distribution with its induced ranking. For any specific ranking $R$, its pre-image $f^{-1}(R)$ is given by the intersection of the simplex $\Delta(\mathcal{X})$ with the $n-1$ open half-spaces defined by $P(x_{i_k}) > P(x_{i_{k+1}})$ for $k = 1, \dots, n-1$.

Because these $n-1$ strict linear inequalities do not reduce the affine dimension of the domain, the pre-image $f^{-1}(R)$ is a non-empty open convex polytope with non-zero $(n-1)$-dimensional Lebesgue measure on the simplex. Consequently, for any valid ranking $R$, there exist uncountably infinitely many distributions $P \in \Delta(\mathcal{X})$ that satisfy $f(P) = R$. The mapping $f$ is therefore strictly non-injective, formally establishing that a ranking alone cannot specify a unique generative distribution.

To illustrate this geometrically, consider the minimal case of two items $\mathcal{X}=\{a,b\}$ ($n=2$). The preference ordering $a \succ b$ defines the open half-line $P(a) > P(b)$. Under the simplex constraint $P(a) + P(b) = 1$, any distribution with $P(a) \in (0.5, 1]$ maps to $a \succ b$. For example, consider two candidate distributions:
\begin{equation}
    \begin{aligned}
        P(a)&=0.51, & P(b)&=0.49,\\
        Q(a)&=0.99, & Q(b)&=0.01.
    \end{aligned}
\end{equation}
Both distributions induce the identical ranking $a \succ b$, yet they assign drastically different probability masses to the items. Thus, a ranking specifies only a broad continuous region of feasible distributions. Directly synthesizing content that respects a user's multi-interest profile fundamentally requires learning the underlying probability distribution, rather than simply optimizing a top-$k$ ordering.

\section{Distributional Underdetermination from Finite Histories}
\label{app:non_identifiability}

We formalize why a finite interaction history cannot uniquely identify a user's underlying preference distribution without structural priors. Consider a measurable content space containing two distinct points with measurable singletons, denoted by $\{0, 1\}$. Let $1\leq n_u<\infty$ and consider two candidate preference distributions:
\begin{equation}
  \begin{aligned}
    P^{(0)} &= \operatorname{Bernoulli}(1/3),\\
    P^{(1)} &= \operatorname{Bernoulli}(2/3).
  \end{aligned}
\end{equation}
Suppose the collective dataset $\mathcal{D}$ is statistically independent of the target history $H_u$ and follows a common marginal law $\mathsf{R}$ under both scenarios. The joint observation measures are therefore
\begin{equation}
    \mathsf{P}_i = (P^{(i)})^{\otimes n_u}\otimes\mathsf{R},
    \qquad i\in\{0,1\}.
    \label{eq:finite_history_worlds}
\end{equation}

\begin{lemma}
No measurable estimator $T(H_u,\mathcal{D})$ can achieve exact recovery almost surely under both worlds; that is, we cannot have $T(H_u,\mathcal{D}) = P^{(i)}$ $\mathsf{P}_i$-almost surely for both $i \in \{0, 1\}$.
\end{lemma}

\begin{proof}
Every binary interaction sequence of length $n_u$ has strictly positive probability under both product measures $(P^{(0)})^{\otimes n_u}$ and $(P^{(1)})^{\otimes n_u}$. Consequently, these two product measures are mutually absolutely continuous, which immediately implies mutual absolute continuity for their joint product measures $\mathsf{P}_0$ and $\mathsf{P}_1$ with the common measure $\mathsf{R}$.

Now, suppose for contradiction that an estimator $T$ satisfies exact recovery in both worlds. Define the event sets $A_i = \{ (H_u, \mathcal{D}) : T(H_u,\mathcal{D})=P^{(i)} \}$ for $i \in \{0, 1\}$. By assumption, $\mathsf{P}_0(A_0) = 1$ and $\mathsf{P}_1(A_1) = 1$. By mutual absolute continuity, $\mathsf{P}_1(A_1) = 1$ requires that $\mathsf{P}_0(A_1) = 1$. Thus,
\begin{equation}
  \begin{aligned}
    \mathsf{P}_0(A_0 \cap A_1)
      &=\mathsf{P}_0(A_0)+\mathsf{P}_0(A_1)\\
      &\quad-\mathsf{P}_0(A_0 \cup A_1)\\
      &=1+1-1=1.
  \end{aligned}
\end{equation}
However, since $P^{(0)} \neq P^{(1)}$, the events are mutually disjoint ($A_0 \cap A_1 = \varnothing$), yielding $\mathsf{P}_0(\varnothing) = 1$, which is a contradiction.
\end{proof}

Concretely, an interaction history consisting solely of zeros has strictly positive probability under both distributions, even though the unobserved content point $\{1\}$ carries probability mass $1/3$ under $P^{(0)}$ and $2/3$ under $P^{(1)}$. More generally, an unobserved interest region with true probability mass $p > 0$ will be completely absent from an i.i.d.\ history of length $n_u$ with probability $(1-p)^{n_u}$.

We emphasize that this counterexample reflects an intrinsic finite-sample limitation rather than an asymptotic non-identifiability claim, as the two sampling distributions are statistically distinct as $n_u \to \infty$. It also does not suggest that cross-user interactions cannot be informative. Rather, it highlights that finite individual interactions combined with uninformative group data are mathematically insufficient for exact distribution recovery, motivating the need for collaborative structural constraints.

\section{Analysis of Local Collaborative Estimation}
\label{app:collaborative_error}

\subsection{Theoretical Setup and Error Bound}
\label{app:theoretical_setup}

To specify the distributional properties considered in the analysis, we fix a nonempty finite collection $\mathcal{F}=\{f_1,\ldots,f_J\}$ of bounded measurable test functions $f_j:\mathcal{X}\to[-1,1]$, chosen prior to observing the data, and define the induced discrepancy:
\begin{equation}
    d_{\mathcal{F}}(P,Q) =\max_{1\leq j\leq J} \left|\int f_j\,\mathrm{d}P-\int f_j\,\mathrm{d}Q\right|.
    \label{eq:preference_discrepancy}
\end{equation}

Let $\mathcal{V}_M$ denote $M\geq1$ reference users in $\mathcal{D}$. We assume users share an underlying family of preference distributions $\{P_s:s\in\mathcal{S}\}$ parameterized by a collaborative state space $\mathcal{S}\subseteq\mathbb{R}^{p}$. We assume that the preference distributions satisfy a Hölder smoothness condition with respect to the collaborative state: for fixed constants $0\leq L<\infty$ and $0<\alpha\leq1$,
\begin{equation}
    d_{\mathcal{F}}(P_s,P_{s'}) \leq L\|s-s'\|^{\alpha}, \qquad \forall s,s'\in\mathcal{S}.
    \label{eq:preference_smoothness}
\end{equation}

Let $\widehat{s}_u,\widehat{s}_v\in\mathcal{S}$ be state estimators, and let collaborative weights satisfy $w_{uv,M}\geq0$ and $\sum_{v\in\mathcal{V}_M}w_{uv,M}=1$. Given deterministic bounds $r_{u,n_u}$, $r_{\mathcal{D},M}$ and bandwidth $h_M$, we assume that with probability at least $1-\eta_{u,M}$, the localization event $\mathcal{E}_{u,M}$ occurs such that:
\begin{equation}
  \begin{aligned}
    \|\widehat{s}_u-s_u\|&\leq r_{u,n_u},\\
    \max_{v\in\mathcal{V}_M}\|\widehat{s}_v-s_v\|&\leq r_{\mathcal{D},M},\\
    w_{uv,M}>0 &\implies \|\widehat{s}_v-\widehat{s}_u\|\leq h_M.
  \end{aligned}
  \label{eq:local_reference_weights}
\end{equation}

We construct the aggregated collaborative estimator
\begin{equation*}
  \widehat{P}^{\mathrm{coll}}_{u,M} =\sum_{v\in\mathcal{V}_M}w_{uv,M}\widehat{P}_v,
\end{equation*}
with effective reference sample size
\begin{equation*}
  m_{\mathrm{eff},u,M} =
  \left(\sum_{v\in\mathcal{V}_M}w_{uv,M}^{2}/m_v\right)^{-1}.
\end{equation*}

\begin{proposition}[Local collaborative estimation]
\label{prop:collaborative_estimation}
Under the preceding shared-structure, smoothness, localization, and sampling conditions, for any $\delta\in(0,1)$, with probability at least $1-\eta_{u,M}-\delta$,
\begin{equation}
  \begin{aligned}
    &d_{\mathcal{F}}\!\left(\widehat{P}^{\mathrm{coll}}_{u,M},P_u^*\right)\\
    &\quad\leq L\bigl(h_M+r_{\mathcal{D},M}+r_{u,n_u}\bigr)^{\alpha}\\
    &\qquad+\sqrt{\frac{2\log(2J/\delta)}{m_{\mathrm{eff},u,M}}}.
  \end{aligned}
  \label{eq:collaborative_error_bound}
\end{equation}
\end{proposition}

\subsection{Conditional Sampling Requirement}
\label{app:collaborative_sampling}

Let $\mathbf{s}_M=(s_u,(s_v)_{v\in\mathcal{V}_M})$ denote the collection of true collaborative states, and define the $\sigma$-algebra
\begin{equation*}
    \mathcal{G}_{u,M}
    =\sigma(H_u,\mathcal{D}^{\mathrm{match}},\mathbf{s}_M).
\end{equation*}
As established in the main text, these states represent fixed but unknown quantities. By construction, all state estimates and collaborative weights are measurable with respect to $\sigma(H_u,\mathcal{D}^{\mathrm{match}})$. The required conditional sampling distribution for our theoretical analysis is
\begin{equation}
    \mathcal{L}\!\left(
        (Y_{v,1:m_v})_{v\in\mathcal{V}_M}
        \,\middle|\,\mathcal{G}_{u,M}
    \right)
    =\bigotimes_{v\in\mathcal{V}_M}P_{s_v}^{\otimes m_v},
    \label{eq:conditional_reference_sampling}
\end{equation}
where $Y_{v,1:m_v}=(Y_{v,1},\ldots,Y_{v,m_v})$ denotes the sequence of estimation samples for peer user $v$.

One sufficient procedure to satisfy this condition relies on rigorous sample splitting. Assuming independent interaction sequences across users, each drawn i.i.d.\ from its respective user's preference distribution, we partition the reference sequences using fixed sizes determined by a rule strictly independent of the empirical realizations. To prevent data leakage, any learned representation, interaction graph, or matching mechanism used to compute the collaborative weights must strictly exclude these designated estimation samples. Merely partitioning the dataset indices is insufficient to establish Equation~\eqref{eq:conditional_reference_sampling} if the matching procedure implicitly absorbs information from both subsets. We emphasize that this strict conditional independence is a rigorous requirement for the theoretical estimator, rather than a descriptive property of arbitrary practical implementations.

We define the localization event $\mathcal{E}_{u,M}$ as the joint occurrence of the conditions in Equation~\eqref{eq:local_reference_weights}, ensuring it is strictly $\mathcal{G}_{u,M}$-measurable. By definition, the non-negative collaborative weights are properly normalized for every realization. In cases where no admissible local neighborhood can be identified, the estimator reverts to a fixed, normalized fallback distribution; such realizations naturally fall outside the typical set $\mathcal{E}_{u,M}$ and are formally bounded in probability by the failure rate $\eta_{u,M}$.

\subsection{Proof of Proposition~\ref{prop:collaborative_estimation}}
\label{app:collaborative_proof}

\begin{proof}
For a probability distribution $P$ and a bounded measurable function $f$, we denote the expectation by $Pf=\int f\,\mathrm{d}P$. Define the weighted population distribution as
\begin{equation*}
    \overline{P}_{u,M}
    =\sum_{v\in\mathcal{V}_M}w_{uv,M}P_{s_v}.
\end{equation*}
By the triangle inequality, we decompose the total error as
\begin{equation}
    \begin{aligned}
        d_{\mathcal{F}}(
            \widehat{P}^{\mathrm{coll}}_{u,M},P_u^*)
        &\leq
        d_{\mathcal{F}}(
            \widehat{P}^{\mathrm{coll}}_{u,M},\overline{P}_{u,M})\\
        &\quad+
        d_{\mathcal{F}}(\overline{P}_{u,M},P_u^*).
    \end{aligned}
    \label{eq:collaborative_error_decomposition}
\end{equation}

Conditioned on the localization event $\mathcal{E}_{u,M}$, any reference user $v$ with a strictly positive weight satisfies
\begin{equation}
  \begin{aligned}
    \|s_v-s_u\| &\leq\|s_v-\widehat{s}_v\|+\|\widehat{s}_v-\widehat{s}_u\|\\
    &\quad+\|\widehat{s}_u-s_u\|\\
    &\leq r_{\mathcal{D},M}+h_M+r_{u,n_u}.
  \end{aligned}
\end{equation}
Leveraging the smoothness condition alongside the non-negativity and normalization of the weights, we bound the transfer bias as
\begin{equation}
  \begin{aligned}
    &d_{\mathcal{F}}(\overline{P}_{u,M},P_u^*)\\
    &\quad\leq\sum_{v\in\mathcal{V}_M}
        w_{uv,M}d_{\mathcal{F}}(P_{s_v},P_{s_u})\\
    &\quad\leq L\bigl(h_M+r_{\mathcal{D},M}+r_{u,n_u}\bigr)^{\alpha}.
  \end{aligned}
  \label{eq:collaborative_transfer_bias}
\end{equation}

Next, we condition on the $\sigma$-algebra $\mathcal{G}_{u,M}$. Under this conditioning, the collaborative weights are deterministic, and Equation~\eqref{eq:conditional_reference_sampling} guarantees that the estimation samples are independent, with each drawn from its respective true preference distribution. For any fixed test function $f\in\mathcal{F}$, the sampling error expands as
\begin{equation}
    \begin{aligned}
        &\widehat{P}^{\mathrm{coll}}_{u,M}f
        -\overline{P}_{u,M}f\\
        &\quad=\sum_{v\in\mathcal{V}_M}\sum_{i=1}^{m_v}
        \frac{w_{uv,M}}{m_v}
        \bigl(f(Y_{v,i})-P_{s_v}f\bigr).
    \end{aligned}
\end{equation}
Each summand is conditionally centered and almost surely bounded within an interval of length $2w_{uv,M}/m_v$. Consequently, the sum of the squared interval lengths is at most
\begin{equation*}
    4\sum_{v\in\mathcal{V}_M}\frac{w_{uv,M}^{2}}{m_v}
    =\frac{4}{m_{\mathrm{eff},u,M}}.
\end{equation*}
Applying Hoeffding's inequality~\citep{hoeffding1963probability} followed by a union bound over the $J$ fixed functions in $\mathcal{F}$, we obtain that for any $t>0$,
\begin{equation}
    \begin{aligned}
        &\Pr\!\left(
            d_{\mathcal{F}}(
                \widehat{P}^{\mathrm{coll}}_{u,M},\overline{P}_{u,M})
            >t
            \,\middle|\,\mathcal{G}_{u,M}
        \right)\\
        &\hspace{2em}\leq
        2J\exp\!\left(-\frac{t^2m_{\mathrm{eff},u,M}}{2}\right).
    \end{aligned}
    \label{eq:conditional_collaborative_tail}
\end{equation}
Since the effective sample size $m_{\mathrm{eff},u,M}$ is $\mathcal{G}_{u,M}$-measurable, we are permitted to plug in the data-dependent conditional threshold
\begin{equation*}
    t=\sqrt{\frac{2\log(2J/\delta)}{m_{\mathrm{eff},u,M}}}.
\end{equation*}
This guarantees that the conditional failure probability is bounded by $\delta$. Taking the expectation over $\mathcal{G}_{u,M}$ unconditionally preserves this bound. By a union bound, intersecting this concentration event with the localization event $\mathcal{E}_{u,M}$ yields a joint success probability of at least $1-\delta-\eta_{u,M}$. Combining the sampling error concentration with the transfer bias bound in Equation~\eqref{eq:collaborative_transfer_bias} proves Equation~\eqref{eq:collaborative_error_bound}.
\end{proof}

\subsection{Consistency of the Local Estimator}
\label{app:collaborative_consistency}

Let the upper bound on the transfer bias be denoted by
\begin{equation*}
    b_{u,M}
    =L\bigl(h_M+r_{\mathcal{D},M}+r_{u,n_u}\bigr)^{\alpha}.
\end{equation*}
Under the asymptotic regime where $\eta_{u,M}\to 0$, $b_{u,M}\to 0$, and $m_{\mathrm{eff},u,M}\xrightarrow{\mathrm{p}}\infty$ as $M \to \infty$ (and $n_u \to \infty$), fix an arbitrary $\epsilon>0$. For all sufficiently large $M$, it is guaranteed that $b_{u,M}\leq\epsilon/2$. Restricted to the localization event $\mathcal{E}_{u,M}$, incurring a total estimation error greater than $\epsilon$ strictly implies that the sampling error must exceed $\epsilon/2$. For any fixed scalar threshold $R>0$, decomposing the probability space based on the effective sample size yields the unconditional tail bound
\begin{equation}
    \begin{aligned}
        &\Pr\!\left(
            d_{\mathcal{F}}(
                \widehat{P}^{\mathrm{coll}}_{u,M},P_u^*)
            >\epsilon
        \right)\\
        &\quad\leq\eta_{u,M}
          +\Pr(m_{\mathrm{eff},u,M}<R)
          \\
        &\qquad+2J\exp(-\epsilon^2R/8).
    \end{aligned}
\end{equation}
We evaluate this limit sequentially. First, taking the limit as $M\to\infty$, the first two probability terms vanish by our regularity assumptions. Subsequently, taking the limit as $R\to\infty$ drives the remaining exponential term to zero. This establishes the asymptotic consistency $d_{\mathcal{F}}(\widehat{P}^{\mathrm{coll}}_{u,M},P_u^*)\xrightarrow{\mathrm{p}}0$ without necessitating the restrictive assumption that the effective sample size is deterministic.

\section{Sampling from the Learned Distribution}
\label{app:generation_consistency}

The sampling operation in Equation~\eqref{eq:method_direct_generation} introduces a finite-sample error distinct from the estimation error of the learned preference distribution. Conditioned on the fitted parameters $\Theta$ and the available data $(H_u,\mathcal{D})$, we draw $K$ independent samples
\begin{equation*}
    \widehat{X}_1,\ldots,\widehat{X}_K
    \overset{\mathrm{iid}}{\sim}
    Q_{\Theta}(\,\cdot\mid H_u,\mathcal{D}).
\end{equation*}
Let the empirical generation distribution be defined as
\begin{equation}
    \widehat{Q}_{\Theta,u}^{(K)}
    =\frac{1}{K}\sum_{k=1}^{K}\delta_{\widehat{X}_k}.
    \label{eq:empirical_generation_law}
\end{equation}
Applying Hoeffding's inequality and a union bound over the fixed finite query class $\mathcal{F}$ yields, for any $t>0$,
\begin{equation}
  \begin{aligned}
    &\Pr\!\Big( d_{\mathcal{F}}\!\left(
      \widehat{Q}_{\Theta,u}^{(K)},Q_{\Theta}(\,\cdot\mid H_u,\mathcal{D})
      \right)>t\\
    &\hspace{8em}\Big|\,\Theta,H_u,\mathcal{D}\Big)\\
    &\quad\leq 2J\exp(-Kt^2/2).
  \end{aligned}
  \label{eq:generation_sampling_tail}
\end{equation}
This tail bound holds because, conditioned on the fitted model and data, each evaluation $f(\widehat{X}_k)$ is strictly bounded in $[-1,1]$ and has conditional expectation $\int f\,\mathrm{d}Q_{\Theta}(\,\cdot\mid H_u,\mathcal{D})$. Thus, the standard bounded-variable concentration argument from Appendix~\ref{app:collaborative_proof} applies directly~\citep{hoeffding1963probability}.

Consequently, for any $\delta\in(0,1)$, it holds with conditional probability at least $1-\delta$ that
\begin{equation}
  \begin{aligned}
    &d_{\mathcal{F}}\!\left(\widehat{Q}_{\Theta,u}^{(K)},P_u^*\right)\\
    &\quad\leq d_{\mathcal{F}}\!\left(Q_{\Theta}(\,\cdot\mid H_u,\mathcal{D}),P_u^*\right)\\
    &\qquad+\sqrt{\frac{2\log(2J/\delta)}{K}}.
  \end{aligned}
  \label{eq:generation_error_decomposition}
\end{equation}
The first term captures the estimation error of the learned distribution, whereas the second term represents the empirical sampling error. Increasing the sample size $K$ controls only the latter.

\begin{table*}[tp]
\centering
\small
\setlength{\tabcolsep}{2pt}
\renewcommand{\arraystretch}{1.12}

\begin{tabular*}{\linewidth}{@{\extracolsep{\fill}}lccc@{}}
\toprule
Conditioning Comparison
& $\Delta$ BGE-M3 $\uparrow$
& $\Delta$ Chinese-CLIP $\uparrow$
& $\Delta$ NLL $\uparrow$ \\
\midrule
Correct vs.\ Null     & $+0.422$ & $+0.408$ & $+\phantom{0}0.791$ \\
Correct vs.\ Shuffled & $+0.344$ & $+0.418$ & $+16.356$ \\
\bottomrule
\end{tabular*}
\caption{Counterfactual conditioning audit of the frozen caption decoder $K_{\mathrm{dec}}$. We report paired improvements ($\Delta$) of conditioning on the Correct embedding over counterfactual baselines across 2,000 validation targets. Here, $\Delta\mathrm{BGE\text{-}M3}$ and $\Delta\mathrm{Chinese\text{-}CLIP}$ denote gains in reconstruction cosine similarity ($\mathrm{Cos}_{\mathrm{Correct}} - \mathrm{Cos}_{\mathrm{Baseline}}$), and $\Delta\mathrm{NLL}$ denotes the reduction in token-level negative log-likelihood ($\mathrm{NLL}_{\mathrm{Baseline}} - \mathrm{NLL}_{\mathrm{Correct}}$).}
\label{tab:decoder_validation}
\end{table*}

For a sequence of learned models and datasets, achieving asymptotic consistency with respect to the true preference distribution additionally requires the estimation error to vanish in probability:
\begin{equation*}
    d_{\mathcal{F}}\!\left(
        Q_{\Theta}(\,\cdot\mid H_u,\mathcal{D}),P_u^*
    \right)\xrightarrow{\mathrm{p}}0.
\end{equation*}
Provided this estimation consistency holds and $K\to\infty$, we have for any $\epsilon>0$:
\begin{equation}
    \begin{aligned}
        &\Pr\!\left(
            d_{\mathcal{F}}(
                \widehat{Q}_{\Theta,u}^{(K)},P_u^*)>\epsilon
        \right)\\
        &\quad\leq
        \Pr\!\left(
            d_{\mathcal{F}}\!\left(
                Q_{\Theta}(\,\cdot\mid H_u,\mathcal{D}),P_u^*
            \right)>\epsilon/2
        \right)\\
        &\qquad+2J\exp(-K\epsilon^2/8)
        \longrightarrow0.
    \end{aligned}
\end{equation}
We note that Proposition~\ref{prop:collaborative_estimation} does not formally establish this required estimation consistency, as it analyzes a different theoretical estimator. Furthermore, all convergence statements in this section strictly apply to the finite query class $\mathcal{F}$ and do not imply weak convergence of the full content distribution.

\section{Instantiation and Validation of the Semantic Encoder--Decoder}
\label{app:decoder_validation}

We instantiate the semantic encoder $e(\cdot)$ with the pretrained text encoder of Chinese-CLIP~\citep{yang2022chineseclip} and the decoding kernel $K_{\mathrm{dec}}$ with an embedding-conditioned caption decoder based on Qwen3.5-9B~\citep{qwen2026qwen35}. Specifically, given a caption $x\in\mathcal{X}$ with projected text feature $f_{\mathrm{text}}(x)\in\mathbb{R}^{d}$, $\ell_2$-normalization places the representation on the unit hypersphere $\mathcal{Z}=\mathbb{S}^{d-1}$ via $e(x)=f_{\mathrm{text}}(x)/\|f_{\mathrm{text}}(x)\|_2$. During preference learning, both $e(\cdot)$ and $K_{\mathrm{dec}}$ remain strictly frozen, and $K_{\mathrm{dec}}$ receives only the sampled coordinate $z \in \mathcal{Z}$ without user interaction histories.

\paragraph{Decoder Training.}
We train the embedding-conditioned caption decoder on embedding--caption pairs. For RecIF, following an initial warm-up on catalog captions, we train the decoder using captions of items positively interacted with by training users. For MicroLens-100K, we initialize the decoder from the RecIF checkpoint and further adapt it using captions from the training split. We freeze the Qwen3.5-9B backbone and optimize only the prefix mapper and LoRA adapters.

During RecIF decoder training, we minimize the autoregressive caption cross-entropy loss, supplemented every four optimization steps with a conditional contrastive loss.
\begin{equation*}
  \mathcal{L}_{\mathrm{dec}}
  =
  \mathcal{L}_{\mathrm{CE}}^{+}
  +
  \lambda_{\mathrm{con}}
  \operatorname{softplus}
  \left(
  m+\mathcal{L}_{\mathrm{CE}}^{+}
  -\mathcal{L}_{\mathrm{CE}}^{-}
  \right),
\end{equation*}
where $\mathcal{L}_{\mathrm{CE}}^{+}$ and $\mathcal{L}_{\mathrm{CE}}^{-}$ denote caption reconstruction losses conditioned on matched and shuffled embeddings, respectively. We set $\lambda_{\mathrm{con}}=0.1$ and \mbox{$m=0.1$}. To improve robustness to generated semantic representations, we perturb input embeddings with probability $0.2$ along random tangent directions on the unit hypersphere, with angular magnitudes uniformly sampled from $[0,\theta_{\max}]$, where $\theta_{\max}\approx 0.05$ radians. MicroLens adaptation uses only the caption cross-entropy loss. The resulting decoder remains frozen throughout preference learning and inference.

\paragraph{Decoder Validation.}
Although $K_{\mathrm{dec}}$ is not assumed to invert $e(\cdot)$ analytically, reliable distribution-level generation requires that $K_{\mathrm{dec}}$ achieve high semantic cycle-consistency and rely strictly on the input coordinate $z \in \mathcal{Z}$ rather than falling back on generic language priors. We validate this property on a held-out set of 2,000 caption targets.

For each ground-truth caption $x \in \mathcal{X}$ and its normalized embedding $z = e(x) \in \mathcal{Z}$, we evaluate the frozen Qwen3.5-9B decoder $K_{\mathrm{dec}}$ from two perspectives. First, we assess generation reconstruction by synthesizing $\widehat{x} = K_{\mathrm{dec}}(z)$ via deterministic greedy decoding and measuring the cosine similarity between $\widehat{x}$ and $x$ using both the in-domain encoder (Chinese-CLIP) and the independent external encoder BGE-M3~\citep{chen2024m3}. Second, we evaluate conditional likelihood via the token-level negative log-likelihood (NLL) and perplexity (PPL) of the ground-truth caption $x$. To test whether decoding is genuinely controlled by the conditioning representation, we compare conditioning on the matched embedding (Correct, $z=e(x)$) against two counterfactual baselines: omitting the embedding prefix (Null) and conditioning on a mismatched embedding randomly drawn from another sample (Shuffled, $z'=e(x')$).

Under Correct conditioning, greedy decoding achieves a Chinese-CLIP cosine similarity of $0.911$ and an independent BGE-M3 cosine similarity of $0.844$, alongside a conditional NLL of $1.202$ ($\mathrm{PPL}=3.33$), zero empty outputs, and $100.0\%$ unique generations. Furthermore, as shown in Table~\ref{tab:decoder_validation}, removing or shuffling the input embedding causes substantial degradation in both semantic similarity and target likelihood. These results confirm that $K_{\mathrm{dec}}$ faithfully translates spherical representations into corresponding textual content.

\section{Source Calibration Objective}
\label{app:source_calibration_objective}

For each user $u$, we draw $K\geq 2$ samples $r_{u,k}\sim P_0$ and compute $g_{u,k}=F_{\theta,C_u}(A_{\psi}(r_{u,k};C_u))$. We evaluate Eq.~\eqref{eq:method_source_objective} against masked targets $\{z_{u,j}\}_{j=1}^{\ell_u}$~using
\begin{equation*}
  \begin{aligned}
  \widehat{\mathcal{L}}_{\mathrm{E},u}
   &=\frac{1}{K\ell_u}\sum_{k=1}^{K}\sum_{j=1}^{\ell_u}d_{\mathrm{E}}(g_{u,k},z_{u,j})\\
   &\quad-\frac{1}{2K(K-1)}\sum_{k\neq k'}d_{\mathrm{E}}(g_{u,k},g_{u,k'}),\\
  \widehat{\mathcal{L}}_{\mathrm{cov},u}
   &=\frac{1}{\ell_u}\sum_{j=1}^{\ell_u}\min_{1\le k\le K}\arccos(g_{u,k}^{\top}z_{u,j}),\\
  \widehat{\mathcal{L}}_{\mathrm{move},u}
   &=\frac{1}{K}\sum_{k=1}^{K}\|\delta_{\psi}(r_{u,k};C_u)\|_2^2,
  \end{aligned}
\end{equation*}
where $d_{\mathrm{E}}(a,b)=\|a-b\|_2$ is the Euclidean chordal distance. The energy and coverage terms use the same formulas as the metrics in Appendix~\ref{app:evaluation_metrics}. During calibration, we compare transport endpoints with masked training targets. At evaluation, we compare embeddings of generated captions with held-out test targets. Appendix~\ref{app:implementation_details} reports the loss weights and optimization settings.

\section{Dataset Details}
\label{app:dataset_details}

\noindent\begin{minipage}{\linewidth}
\captionsetup{type=table}
\centering

\small
\setlength{\tabcolsep}{2pt}
\begin{tabular*}{\linewidth}{@{\extracolsep{\fill}}lrrr@{}}
\toprule
Dataset & Users & Items & Interactions \\
\midrule
RecIF
& 156,245
& 11,589,098
& 75,671,142 \\
MicroLens-100K
& 100,000
& 19,738
& 719,405 \\
\bottomrule
\end{tabular*}
\caption{Dataset statistics.}
\label{tab:dataset_statistics}
\end{minipage}\par

\section{Additional Implementation Details}
\label{app:implementation_details}

\paragraph{Within-user interaction split.}
For each evaluation user, we partition valid positive interactions into observed history and held-out targets using a hash ordering with a fixed seed. For RecIF, we hold out 10\% of each user's interactions, with a minimum of 16 and a maximum of 32. For MicroLens, we hold out 20\%, with a minimum of 2 and a maximum of 4. The remaining interactions form the observed history. The partition is fixed across all compared methods. Held-out targets are used only for evaluation and are excluded from the construction of the user's generation conditions.

\paragraph{Baseline adaptations.}
We adapt existing personalization methods to video caption generation conditioned on user history, treating the descriptions of videos in a user's observed interactions as preference observations. For methods originally requiring explicit task inputs, we specify the task as generating new video descriptions based on the user's history and use preference information derived from that history to construct the required personalization conditions. The baselines use their respective mechanisms for history retrieval, user representation, or collaborative information integration to construct generation conditions and produce a collection of video captions for each user, evaluated under the same set-level evaluation protocol.
The conditional spherical mixture uses von Mises--Fisher components centered on historical interactions and retrieved collaborative evidence. We learn the mixture weights and concentration parameters by maximizing the likelihood of masked target embeddings. The baseline uses the same frozen caption decoder as our framework.

\paragraph{Architecture specifications.}
The semantic space $\mathcal{Z}$ is defined on $\mathbb{S}^{d-1}$ with a projected dimension of $d = 512$. The dual-view transport network consists of 10 transformer blocks with a hidden dimension of 512. A lightweight prefix mapper maps each sampled embedding to a continuous prefix \citep{mokady2021clipcap} for the Qwen3.5-9B decoder. The frozen XSimGCL model uses two propagation layers and 128-dimensional embeddings.

\paragraph{Context and transport training.}
We use eight 80\,GB NVIDIA A100 GPUs and AdamW \citep{loshchilov2019decoupled} with weight decay 0.01 and gradient clipping at 1.0. Supplementary context is retrieved using only the current visible history, with padding masks for shorter context sets. We train the dual-view transport using dynamically sampled episodes with disjoint history and target sets. The learning rate is set to $4 \times 10^{-5}$ for the transport and fusion modules, and $2 \times 10^{-5}$ for the condition encoders, accompanied by a linear warmup of 500 steps. The context InfoNCE loss weight is set to $\lambda_{\mathrm{ctx}} \approx 0.012$. The content encoder, context retriever, and caption decoder remain frozen throughout preference learning.

\paragraph{Source calibration and decoding.}
After transport training, we freeze the transport and its conditioning encoders to optimize only the source adapter. The adapter is trained using a global batch size of 512 users. We use a learning rate of $10^{-4}$ with 500 warmup steps. The calibration objectives are weighted by $\lambda_{\mathrm{cov}} = 0.10$ and $\lambda_{\mathrm{move}} = 0.01$. Gradients propagate through the numerical ODE solver directly to the adapter. At inference, we transport calibrated source samples under history and context conditioning via 32-step spherical Heun integration and map the endpoints to continuous prefixes for the frozen caption decoder. Generated captions are neither reranked nor filtered using held-out targets. The core implementation is anonymously available at \url{https://anonymous.4open.science/r/PCGaPDC-485E/}.

\section{Quantitative Evaluation Metrics}
\label{app:evaluation_metrics}

All quantitative semantic metrics are computed in the normalized representation space. For each test user $u$, let $G_u = \{g_i\}_{i=1}^K$ denote the set of generated samples (with generation size $K=64$), $H_u = \{h_j\}_{j=1}^L$ denote the observed historical interactions, and $T_u = \{t_m\}_{m=1}^M$ denote the held-out target interactions. All feature vectors are extracted using a frozen Chinese-CLIP encoder and $\ell_2$-normalized to lie on the unit hypersphere $\mathbb{S}^{d-1}$. We denote the standard cosine similarity as $\operatorname{sim}(x,y) = x^\top y$.

All metrics are first computed independently per user and then aggregated via a macro-average across the test population: $\frac{1}{U}\sum_{u=1}^U \operatorname{Metric}_u$.

\paragraph{History-nearest.} This diagnostic metric measures how closely the generated samples replicate the user's observed history. It is defined as the average maximum cosine similarity between each generated sample and the historical interactions:
\begin{equation}
  \begin{aligned}
    &\operatorname{HistoryNearest}_u\\
    &\quad= \frac{1}{K} \sum_{i=1}^{K} \max_{1 \le j \le L} \operatorname{sim}(g_i, h_j).
  \end{aligned}
\end{equation}
While a moderately high value indicates historical consistency, an excessively high score often implies generation collapse toward memorizing past behaviors rather than exploring unobserved interests.

\paragraph{Target-best.}
This target-centric metric measures how closely each held-out target is matched by its nearest generated caption:
\begin{equation}
\operatorname{TargetBest}_u = \frac{1}{M}\sum_{m=1}^{M}\max_{1\leq i\leq K}\operatorname{sim}(g_i,t_m).
\end{equation}
Higher values indicate stronger best-match semantic alignment with held-out targets. This metric does not assess the quality or relevance of every generated caption.

\paragraph{Coverage.}
We measure target-side semantic coverage using the average nearest-neighbor angular distance from held-out targets to generated samples:
\begin{equation}
  \begin{aligned}
    &\operatorname{Coverage}_u\\
    &\quad= \frac{1}{M}\sum_{m=1}^{M}\min_{1\leq i\leq K}\arccos\!\left(\operatorname{sim}(g_i,t_m)\right).
  \end{aligned}
\end{equation}
Lower values indicate smaller average distances from targets to their closest generated counterparts. Like Target-best, this metric measures target-side coverage rather than generation-side precision or probability-mass calibration.

\paragraph{Future-mode coverage.}
To assess coverage across distinct interests represented in held-out interactions, we evaluate the proportion of held-out target modes supported by generated samples under a thresholded nearest-target assignment rule. We first cluster the target interactions $T_u$ into $J_u$ distinct modes using average-linkage hierarchical clustering under the cosine distance $d_{\cos}(a,b)=1-\operatorname{sim}(a,b)$, cutting the dendrogram at a distance threshold of $1-\tau$ (with $\tau\approx0.69$ for both datasets). Let $c(t_m)\in\{1,\ldots,J_u\}$ denote the mode label of target $t_m$. Each generated sample $g_i$ is then assigned to its nearest target $t_{m(i)}$, where $m(i)=\operatorname*{arg\,max}_{1\le m\le M}\operatorname{sim}(g_i,t_m)$ (breaking ties deterministically), and supports mode $c(t_{m(i)})$ only if $\operatorname{sim}(g_i,t_{m(i)})\ge\tau$. The metric computes the fraction of unique target modes supported across all $K$ generations:
\begin{equation}
  \begin{aligned}
    &\operatorname{FutureModeCoverage}_u\\
    &=\frac{1}{J_u}\Big|\big\{c(t_{m(i)}):1\le i\le K,\\
    &\hspace{5em}\operatorname{sim}(g_i,t_{m(i)})\ge\tau\big\}\Big|.
  \end{aligned}
  \label{eq:future_mode_coverage}
\end{equation}
Higher values indicate broader coverage of held-out target modes, where each generated sample supports at most one mode and each covered mode is counted once.

\paragraph{Energy score.}
We evaluate probabilistic predictions using a lower-is-better energy score~\citep{gneiting2007proper}, based on the Euclidean chordal distance $d_{\mathrm{chord}}(x,y)=\|x-y\|_2=\sqrt{2-2x^\top y}$. We estimate the mean score over held-out targets as
\begin{equation}
  \begin{aligned}
    &\operatorname{Energy}_u\\
    &=\frac{1}{KM}\sum_{i=1}^{K}\sum_{m=1}^{M}d_{\mathrm{chord}}(g_i,t_m)\\
    &\quad-\frac{1}{2K(K-1)}\sum_{i\neq j}d_{\mathrm{chord}}(g_i,g_j).
  \end{aligned}
\end{equation}
Lower values indicate better distributional predictions under this score. For a fixed held-out target set with $M\geq2$, the corresponding unbiased two-sample energy-distance estimate equals twice this score minus the mean pairwise distance between distinct targets. This target-only term does not affect comparisons between methods evaluated on the same users and targets. The reported score is not a zero-normalized distance.

\paragraph{Unbiased Maximum Mean Discrepancy ($\mathrm{MMD}^2$-U).}
We evaluate distributional agreement in the fixed semantic representation space using the unbiased two-sample $\mathrm{MMD}^2$ estimator~\citep{gretton2012kernel}:
\begin{equation}
  \begin{aligned}
    \operatorname{MMD}^{2}_{U,u}
     &=\frac{1}{K(K-1)}\sum_{i\neq j} k_{\sigma}(g_i,g_j)\\
     &\quad+\frac{1}{M(M-1)}\sum_{a\neq b} k_{\sigma}(t_a,t_b)\\
     &\quad-\frac{2}{KM}\sum_{i=1}^{K}\sum_{m=1}^{M} k_{\sigma}(g_i,t_m).
  \end{aligned}
\end{equation}
For both datasets, we use a Gaussian kernel based on the Euclidean chordal distance between normalized representations:
\begin{equation}
  \begin{aligned}
    k_{\sigma}(x,y)&=\exp\!\left(-\frac{\|x-y\|_2^2}{2\sigma^2}\right)\\
    &=\exp\!\left(-\frac{1-x^\top y}{\sigma^2}\right).
  \end{aligned}
\end{equation}
The bandwidth is fixed across all compared methods within each dataset. The estimator requires at least two generated samples and two held-out targets. Users with fewer than two held-out targets are excluded only from MMD aggregation, using the same eligible-user set for all methods.

\subsection{Detailed LLM-based Assessment Protocol}
\label{app:llm_protocol_details}

Our judges are GPT-5.6 Sol \citep{openai2026gpt56}, Gemini 3.8 Flash \citep{google2026gemini38}, GLM-5.3-Flash \citep{glm5team2026glm5vibecodingagentic}, Gemma~4~31B \citep{gemmateam2026gemma4}, and Qwen3.8-27B \citep{qwen2026qwen38}. We design a highly structured, five-phase LLM-as-a-judge pipeline (P1--P5). This pipeline strictly isolates target information from history processing to prevent information leakage and employs bidirectional swapping to reduce position bias. All evaluations are conducted using strict JSON schemas for structural validation.

\paragraph{Phases 1 \& 2: Target Aspect Extraction and History Support Annotation.}
To objectively evaluate incremental completion (Q3), we must first identify which held-out targets are truly ``unobserved'' in the history. In \textbf{P1}, the evaluator extracts distinct primary semantic aspects strictly from the held-out targets without accessing any generated outputs. Synonymous interests are merged, and ambiguous items are discarded. In \textbf{P2}, the evaluator compares the observed history chunks against these frozen target aspects, categorizing the historical support into levels such as \textit{observed}, \textit{weakly observed}, \textit{weakly partial}, or \textit{not observed}. Targets falling into the weak or unobserved categories form the basis for evaluating incremental coverage.

\paragraph{Phase 3: Intrinsic Caption Quality Assessment.}
Before computing semantic coverage, \textbf{P3} filters out degenerate generations. The evaluator scores each generated caption on a 0-2 scale based solely on its intrinsic expressiveness, without seeing the target interactions:
\begin{itemize}[leftmargin=1.2em,noitemsep,topsep=2pt]
    \item \textbf{0:} Empty, incomprehensible, or severely fragmented.
    \item \textbf{1:} Broadly understandable but generic, templated, or lacking specific detail.
    \item \textbf{2:} Clear, coherent, and expressing recognizable, specific content.
\end{itemize}
Only captions scoring a 2 are considered ``valid'' in subsequent coverage calculations, strictly penalizing models that generate diverse but nonsensical text.

\paragraph{Phase 4: Set-Level Preference Comparison (Q1).}
In \textbf{P4}, the evaluator compares two anonymous generated sets (Model A and Model B) in their entirety, conditioned on the user's history and held-out targets. The evaluation considers four dimensions: \textit{Relevance} (alignment with observed behaviors), \textit{Coverage} (representation of multiple distinct interests), \textit{Frequency} (proportional allocation of generated modes), and \textit{Validity} (absence of degenerate outputs).

To reduce position bias, each judge compares the same two sets in both presentation orders (AB and BA). We map each decision back to the corresponding method and average the two scores for Q1 (Appendix~\ref{app:llm_metrics_definition}).

\begin{figure*}[tp]
\centering
\begin{minipage}{0.97\linewidth}
\hrule
\medskip
\small
\textbf{Prompt Excerpt for Set-Level Preference Comparison (Phase 4)}\par
\medskip
Given a user's historical interactions, held-out targets, and two anonymous generated candidate sets (Set A and Set B), you are an expert personalized preference analysis assistant. Compare the two sets as a whole, using held-out targets as primary evidence and historical interactions as context.

\smallskip
\textbf{Scoring Dimensions}
\begin{itemize}[leftmargin=1.2em,noitemsep,topsep=2pt]
    \item \textbf{Overall.} Which set better fits the user's interests overall, considering relevance, coverage, topic frequency, and caption quality?
    \item \textbf{Relevance.} Does the set align with the user's observed historical evidence?
    \item \textbf{Coverage.} Are the multiple distinct interests from the targets covered?
    \item \textbf{Frequency.} Are the relative frequencies of different interests consistent with the available preference evidence?
    \item \textbf{Validity.} Which set contains fewer empty, incoherent, or generic captions?
\end{itemize}

\smallskip
Give a separate decision for each field. Choose \texttt{A} or \texttt{B} for the preferred set, \texttt{tie} for equal preference, or \texttt{insufficient} if the evidence is inadequate. Provide brief, verifiable evidence and return only valid JSON.
\begin{verbatim}
{
  "overall": "A",
  "diagnostics": {
    "relevance": "A",
    "coverage": "B",
    "frequency": "A",
    "validity": "tie"
  },
  "evidence": [],
  "uncertainty_note": ""
}
\end{verbatim}
\medskip
\hrule
\end{minipage}
\end{figure*}

\paragraph{Phase 5: Target-to-Candidate Semantic Matching (Q2 \& Q3).}
In \textbf{P5}, we evaluate fine-grained target-level support. The evaluator scores the semantic correspondence between a specific held-out target and each candidate in the fully anonymized and randomly shuffled generated set on a 0-3 scale:
\begin{itemize}[leftmargin=1.2em,noitemsep,topsep=2pt]
    \item \textbf{0:} No meaningful semantic correspondence.
    \item \textbf{1:} Shares only broad domains or generic keywords.
    \item \textbf{2:} Matches the substantive interest/activity, but lacks sufficient detail.
    \item \textbf{3:} Highly matched core semantics and key details.
\end{itemize}
A semantic alignment score of 2 or 3 indicates a strong match. For valid coverage, the matched caption must also receive a quality score of 2 in Phase 3. This phase drives the calculation for Target-level Support (\textbf{Q2}) and, when restricted to the weak-history targets identified in P2, computes Incremental Completion~(\textbf{Q3}).

\subsection{Metrics for Set-level LLM Evaluation}
\label{app:llm_metrics_definition}

We formalize the computation of the four metrics presented in Table~\ref{tab:llm_judge_results} based on the LLM-as-a-judge pairwise evaluations in Section~\ref{sec:experiments}. Let $\mathcal{T}_u$ denote the set of held-out targets for user $u$, and $\mathcal{S}_u$ denote the generated set of captions. For each judge and baseline comparison, we compute each metric per user and average the resulting scores across eligible users.

\paragraph{Win rate (WR).} For each judge and baseline, let $\mathcal{U}$ denote the users with scorable Q1 decisions in both orders. For user $u$ and order $o$, $d_u^o$ is the outcome for our method. A win earns 1 point, a tie earns 0.5, and a loss earns 0. We average over both orders and all users.
\begin{equation}
  \boxed{
  \begin{aligned}
    &\mathrm{WR} = \frac{100\%}{2|\mathcal{U}|}
       \sum_{u\in\mathcal{U}}
       \sum_{o\in\{\mathrm{AB},\mathrm{BA}\}}\\
    &\qquad \Bigl[\mathbb{I}(d_u^o=\mathrm{Win})
        + \tfrac{1}{2}\mathbb{I}(d_u^o=\mathrm{Tie})\Bigr]
  \end{aligned}
  }
\end{equation}
Here $\mathbb{I}(\cdot)$ is the indicator function.

\par
\begingroup\displaywidowpenalty=10000
\paragraph{Best-match (BM).} For target-level support quality (Q2), the LLM assigns a semantic alignment score $s(x, t) \in \{0, 1, 2, 3\}$ for each generated caption $x \in \mathcal{S}_u$ against a target $t \in \mathcal{T}_u$. We compute each user's best-match score by averaging the maximum semantic alignment achieved for each held-out target,
\begin{equation}
    \mathrm{BM}_u = \frac{1}{|\mathcal{T}_u|} \sum_{t \in \mathcal{T}_u} \max_{x \in \mathcal{S}_u} s(x, t).
\end{equation}\par\endgroup

\paragraph{Valid coverage (VC).} Valid coverage strictly isolates successful hits driven by intrinsically high-quality generations. A generation $x$ is deemed valid only if it receives a maximum intrinsic quality score $q(x) = 2$ (on a $0\text{-}2$ scale). A target $t$ is covered if there exists at least one valid generation $x \in \mathcal{S}_u$ that achieves a strong semantic match ($s(x, t) \ge 2$). We compute valid coverage for each user as
\begin{equation}
  \begin{aligned}
    &\mathrm{VC}_u=\frac{1}{|\mathcal{T}_u|}\sum_{t\in\mathcal{T}_u}\\
    &\quad \mathbb{I}\Big(\exists x\in\mathcal{S}_u:q(x)=2\land s(x,t)\ge 2\Big).
  \end{aligned}
  \label{eq:vc_metric}
\end{equation}

\paragraph{Incremental valid coverage (IVC).} For incremental completion (Q3), we focus on the subset of under-represented or unseen targets $\mathcal{T}_u^{\text{inc}} \subseteq \mathcal{T}_u$, which consists of held-out targets annotated in Phase 2 as either weakly supported (\textit{weakly observed}, \textit{weakly partial}) or completely absent (\textit{not observed}) in the user's observed history. We compute IVC using the per-user coverage criterion in Eq.~\eqref{eq:vc_metric}, restricted to incremental targets with complete annotations across the compared methods. We average coverage over these targets within each user, excluding users without eligible incremental targets. This quantifies the model's ability to move beyond dominant historical behaviors and complete weakly evidenced or unobserved preference regions.

\begin{table*}[!t]
    \centering
    \small
\setlength{\tabcolsep}{2pt}
    \renewcommand{\arraystretch}{1.12}

    \begin{tabular*}{\linewidth}{@{\extracolsep{\fill}}lcccc@{}}
        \toprule
        & \multicolumn{2}{c}{All targets $\uparrow$}
        & \multicolumn{2}{c}{Weak-history targets $\uparrow$} \\
        \cmidrule(lr){2-3}
        \cmidrule(lr){4-5}
        Dataset
        & Random evidence
        & Collaborative evidence
        & Random evidence
        & Collaborative evidence \\
        \midrule
        RecIF
        & 0.6270
        & \textbf{0.6459}
        & 0.6066
        & \textbf{0.6252} \\
        MicroLens-100K
        & 0.6143
        & \textbf{0.6365}
        & 0.6141
        & \textbf{0.6250} \\
        \bottomrule
    \end{tabular*}
\caption{Target alignment of retrieved collaborative evidence and random reference evidence. Both conditions use eight evidence items per user. We report mean maximum cosine similarity on all held-out targets and on the weak-history subset $\mathcal{T}_u^{\mathrm{inc}}$. Higher values indicate stronger alignment.}
\label{tab:collaborative_evidence}
\end{table*}

\begin{table*}[!t]
\centering
\small
\setlength{\tabcolsep}{2pt}
\renewcommand{\arraystretch}{1.05}

\newcommand{\calibrationci}[3]{%
  \ensuremath{\vcenter{\hbox{%
    \shortstack[c]{#1\\[2pt]{\scriptsize [#2, #3]}}%
  }}}%
}

\begin{tabular*}{\textwidth}{@{\extracolsep{\fill}}lccccc@{}}
\toprule
Statistic
& TB $\uparrow$
& Cov. $\downarrow$
& FMC $\uparrow$
& ES $\downarrow$
& $\mathrm{MMD}^{2}$-U $\downarrow$ \\
\midrule

\multicolumn{6}{l}{\textit{Dataset: RecIF}} \\[6pt]

Gain $\Delta$
& \calibrationci{+0.010}{0.008863}{0.011117}
& \calibrationci{+0.016}{0.014288}{0.017693}
& \calibrationci{+0.021}{0.010257}{0.031828}
& \calibrationci{+0.001}{0.000705}{0.001300}
& \calibrationci{+0.00024}{0.000159}{0.000325}
\\[10pt]

Significance
& $p < 0.01$
& $p < 0.01$
& $p < 0.01$
& $p < 0.01$
& $p < 0.01$
\\[10pt]

\midrule
\multicolumn{6}{l}{\textit{Dataset: MicroLens-100K}} \\[6pt]

Gain $\Delta$
& \calibrationci{+0.004}{0.003055}{0.004945}
& \calibrationci{+0.002}{0.000328}{0.003643}
& \calibrationci{+0.012}{0.007635}{0.016329}
& \calibrationci{+0.005}{0.004319}{0.005687}
& \calibrationci{+0.00094}{0.000322}{0.001569}
\\[10pt]

Significance
& $p < 0.01$
& $p < 0.05$
& $p < 0.01$
& $p < 0.01$
& $p < 0.01$
\\[10pt]

\bottomrule
\end{tabular*}
\caption{\textbf{Statistical assessment of source calibration.}
We compare Dual-view RFM + Calibration with Dual-view RFM.
For higher-is-better metrics, $\Delta$ is the calibrated score minus
the uncalibrated score; for lower-is-better metrics, the subtraction
is reversed. Positive $\Delta$ therefore indicates improvement.
The $95\%$ percentile bootstrap confidence interval is shown below
each gain, followed by the two-sided $p$-value bound in a separate row.}
\label{tab:calibration_significance}
\end{table*}

\section{Evaluation of Collaborative Evidence}
\label{app:collaborative_evidence}

We compare the collaborative evidence retrieved in Section~\ref{sec:dual_view_rfm} with randomly selected reference evidence. For each evaluation user $u$, both conditions contain eight evidence items and are evaluated against the same held-out targets. This comparison examines whether the matching procedure selects content that is more closely aligned with the user's withheld interactions.

Let $E_u$ denote the retrieved collaborative evidence and $E_u^{\mathrm{rand}}$ the random reference evidence. For a nonempty target subset $\mathcal{T}$, we compute
\begin{equation}
    \operatorname{Align}_u(E,\mathcal{T})
    =
    \frac{1}{|\mathcal{T}|}
    \sum_{t \in \mathcal{T}}
    \max_{x \in E}
    \operatorname{sim}(x,t),
    \label{eq:evidence_target_alignment}
\end{equation}
where $\operatorname{sim}(x,t)$ is the cosine similarity between normalized caption embeddings. Each target is matched to its most similar evidence item, and these similarities are averaged over the target subset.

We evaluate alignment on all held-out targets $\mathcal{T}_u$ and on the weak-history subset $\mathcal{T}_u^{\mathrm{inc}}$ defined in Appendix~\ref{app:llm_metrics_definition}. The latter uses the existing Phase~2 history-support annotations in Appendix~\ref{app:llm_protocol_details}, including targets labeled weakly observed, weakly partial, or not observed. The same target subsets are used for both evidence conditions.

Table~\ref{tab:collaborative_evidence} shows that collaborative evidence achieves higher target alignment than random reference evidence on both datasets. The same pattern holds for targets whose interests are weakly represented or absent in the visible history. These results support the use of behavioral matching to select reference content relevant to the user's held-out interests.

\begin{table}[!t]
\centering
\small
\setlength{\tabcolsep}{1.5pt}
\renewcommand{\arraystretch}{1.23}
\begin{tabular*}{\linewidth}{@{\extracolsep{\fill}}llccccc@{}}
\toprule
 & & \multicolumn{5}{c}{\textbf{Visible history length}} \\
\cmidrule(l){3-7}
Metric & Method & 8 & 16 & 32 & 64 & 128 \\
\midrule
HN & PPlug & 0.680 & 0.703 & 0.724 & 0.744 & 0.762 \\
 & Ours & 0.663 & 0.693 & 0.719 & 0.743 & 0.760 \\
\addlinespace[3pt]
TB $\uparrow$ & PPlug & 0.719 & 0.722 & 0.724 & 0.726 & 0.727 \\
 & Ours & \textbf{0.739} & \textbf{0.743} & \textbf{0.748} & \textbf{0.752} & \textbf{0.754} \\
\addlinespace[3pt]
Cov. $\downarrow$ & PPlug & 0.760 & 0.754 & 0.751 & 0.748 & 0.747 \\
 & Ours & \textbf{0.730} & \textbf{0.723} & \textbf{0.719} & \textbf{0.711} & \textbf{0.708} \\
\addlinespace[3pt]
FMC $\uparrow$ & PPlug & 0.588 & 0.612 & 0.609 & 0.620 & 0.613 \\
 & Ours & \textbf{0.658} & \textbf{0.653} & \textbf{0.679} & \textbf{0.692} & \textbf{0.700} \\
\addlinespace[3pt]
ES $\downarrow$ & PPlug & 0.498 & 0.493 & 0.489 & 0.488 & 0.487 \\
 & Ours & \textbf{0.484} & \textbf{0.481} & \textbf{0.480} & \textbf{0.479} & \textbf{0.478} \\
\addlinespace[3pt]
$\mathrm{MMD}^2$-U $\downarrow$ & PPlug & 0.0048 & 0.0041 & 0.0037 & 0.0037 & 0.0037 \\
 & Ours & \textbf{0.0027} & \textbf{0.0024} & \textbf{0.0021} & \textbf{0.0020} & \textbf{0.0020} \\
\bottomrule
\end{tabular*}
\caption{\textbf{History length on RecIF.} Columns give the number of visible interactions. Bold marks the better score at each length. HN has no preferred direction.}
\label{tab:history_length}
\end{table}

\section{Effect of Source Calibration}
\label{app:calibration_gains}

Table~\ref{tab:calibration_significance} compares Dual-view RFM with and without source calibration (Table~\ref{tab:ablation}). Positive gains indicate increases in TB and FMC or decreases in Cov., ES, and $\mathrm{MMD}^{2}$-U.
We use user-level paired bootstrapping with 2,000 resamples to compute 95\% percentile confidence intervals for calibration gains and perform two-sided significance tests.

\section{Detailed Results by LLM Judge}
\label{app:individual_llm_judges}

Tables~\ref{tab:judge_gpt_gemini} and~\ref{tab:judge_glm_gemma_qwen} report each judge's scores on RecIF and MicroLens-100K. For each dataset, baseline, and metric, Table~\ref{tab:llm_judge_results} reports the arithmetic mean of the five scores, giving each judge equal weight.

\begin{table*}[tp]
\centering
\fontsize{10pt}{11.5pt}\selectfont
\setlength{\tabcolsep}{1.7pt}
\renewcommand{\arraystretch}{1.09}

\newcommand{\judgepair}[2]{%
  \makebox[2.34em][r]{#1}%
  \hspace{0.48em}\vrule width 0.33pt\hspace{0.48em}%
  \makebox[2.34em][r]{#2}%
}

\begin{tabular*}{\linewidth}{@{\extracolsep{\fill}}lcccc@{}}
\toprule
& \shortstack{\textbf{Q1: Overall}\\\textbf{Preference}}
& \multicolumn{2}{c}{\shortstack{\textbf{Q2: Target-level}\\\textbf{Support}}}
& \shortstack{\textbf{Q3: Incremental}\\\textbf{Completion}} \\
\cmidrule(lr){2-2}\cmidrule(lr){3-4}\cmidrule(lr){5-5}
\raisebox{2.5ex}[0pt][0pt]{\textbf{Ours} \textit{vs.} Baseline}
& WR $\uparrow$ (\%)
& $\Delta$BM $\uparrow$
& $\Delta$VC $\uparrow$ (pp)
& $\Delta$IVC $\uparrow$ (pp) \\
\midrule
\multicolumn{5}{@{}l}{\textit{Dataset: RecIF}} \\
Task-only
& \judgepair{99.2}{100.0}
& \judgepair{+1.60}{+1.01}
& \judgepair{+68.8}{+21.5}
& \judgepair{+38.2}{+10.8} \\
Full-history
& \judgepair{67.5}{80.5}
& \judgepair{+0.31}{+0.20}
& \judgepair{+18.2}{+\phantom{0}3.9}
& \judgepair{+20.5}{+\phantom{0}2.5} \\
LaMP-IPA
& \judgepair{73.7}{89.5}
& \judgepair{+0.53}{+0.36}
& \judgepair{+26.4}{+\phantom{0}7.3}
& \judgepair{+16.2}{+\phantom{0}5.7} \\
PPlug
& \judgepair{59.7}{67.3}
& \judgepair{+0.12}{+0.13}
& \judgepair{+\phantom{0}4.3}{+\phantom{0}3.9}
& \judgepair{+\phantom{0}4.9}{+\phantom{0}6.3} \\
CFRAG
& \judgepair{64.5}{79.3}
& \judgepair{+0.48}{+0.28}
& \judgepair{+25.9}{+\phantom{0}7.0}
& \judgepair{+22.6}{+\phantom{0}5.3} \\
ClusterRAG
& \judgepair{72.9}{95.7}
& \judgepair{+0.71}{+0.47}
& \judgepair{+30.5}{+11.0}
& \judgepair{+22.5}{+\phantom{0}8.5} \\
Conditional spherical mixture 
& \judgepair{63.1}{66.3}
& \judgepair{+0.28}{+0.25}
& \judgepair{+\phantom{0}6.9}{+\phantom{0}8.5}
& \judgepair{+11.4}{+\phantom{0}7.9} \\
\midrule
\multicolumn{5}{@{}l}{\textit{Dataset: MicroLens-100K}} \\
Task-only
& \judgepair{96.5}{98.4}
& \judgepair{+1.50}{+0.91}
& \judgepair{+64.8}{+13.1}
& \judgepair{+62.5}{+11.8} \\
Full-history
& \judgepair{84.8}{92.6}
& \judgepair{+1.05}{+0.74}
& \judgepair{+56.5}{+10.7}
& \judgepair{+55.7}{+\phantom{0}9.4} \\
LaMP-IPA
& \judgepair{79.7}{95.3}
& \judgepair{+1.00}{+0.70}
& \judgepair{+52.0}{+12.3}
& \judgepair{+50.6}{+11.0} \\
PPlug
& \judgepair{63.9}{59.2}
& \judgepair{+0.33}{+0.19}
& \judgepair{+25.5}{+\phantom{0}8.2}
& \judgepair{+25.1}{+\phantom{0}7.0} \\
CFRAG
& \judgepair{83.2}{97.7}
& \judgepair{+1.20}{+0.71}
& \judgepair{+63.4}{+11.7}
& \judgepair{+62.3}{+10.7} \\
ClusterRAG
& \judgepair{73.4}{92.2}
& \judgepair{+1.19}{+0.72}
& \judgepair{+57.6}{+\phantom{0}9.2}
& \judgepair{+56.4}{+\phantom{0}7.8} \\
Conditional spherical mixture 
& \judgepair{64.9}{62.9}
& \judgepair{+0.42}{+0.32}
& \judgepair{+29.9}{+10.6}
& \judgepair{+30.1}{+\phantom{0}9.3} \\
\bottomrule
\end{tabular*}
\caption{\textbf{Set-level LLM evaluation.}
Each cell reports scores from \textbf{GPT-5.6~Sol} (left) and \textbf{Gemini~3.8~Flash} (right).
Metric definitions follow Table~\ref{tab:llm_judge_results}.}
\label{tab:judge_gpt_gemini}
\end{table*}

\begin{table*}[tp]
\centering
\fontsize{9pt}{11.5pt}\selectfont
\setlength{\tabcolsep}{1.7pt}
\renewcommand{\arraystretch}{1.09}

\newcommand{\judgetriple}[3]{%
  \makebox[2.34em][r]{#1}%
  \hspace{0.26em}\vrule width 0.33pt\hspace{0.26em}%
  \makebox[2.34em][r]{#2}%
  \hspace{0.26em}\vrule width 0.33pt\hspace{0.26em}%
  \makebox[2.34em][r]{#3}%
}

\begin{tabular*}{\linewidth}{@{\extracolsep{\fill}}lcccc@{}}
\toprule
& \shortstack{\textbf{Q1: Overall}\\\textbf{Preference}}
& \multicolumn{2}{c}{\shortstack{\textbf{Q2: Target-level}\\\textbf{Support}}}
& \shortstack{\textbf{Q3: Incremental}\\\textbf{Completion}} \\
\cmidrule(lr){2-2}\cmidrule(lr){3-4}\cmidrule(lr){5-5}
\raisebox{2.5ex}[0pt][0pt]{\textbf{Ours} \textit{vs.} Baseline}
& WR $\uparrow$ (\%)
& $\Delta$BM $\uparrow$
& $\Delta$VC $\uparrow$ (pp)
& $\Delta$IVC $\uparrow$ (pp) \\
\midrule
\multicolumn{5}{@{}l}{\textit{Dataset: RecIF}} \\
Task-only
& \judgetriple{100.0}{100.0}{99.6}
& \judgetriple{+1.50}{+1.43}{+1.29}
& \judgetriple{+52.9}{+55.1}{+60.9}
& \judgetriple{+23.9}{+19.6}{+22.5} \\
Full-history
& \judgetriple{64.9}{60.9}{63.2}
& \judgetriple{+0.54}{+0.52}{+0.35}
& \judgetriple{+24.4}{+26.0}{+20.1}
& \judgetriple{+13.6}{+16.1}{+\phantom{0}9.4} \\
LaMP-IPA
& \judgetriple{72.0}{75.8}{70.7}
& \judgetriple{+0.66}{+0.63}{+0.48}
& \judgetriple{+28.6}{+30.5}{+21.6}
& \judgetriple{+18.2}{+23.2}{+14.5} \\
PPlug
& \judgetriple{63.2}{66.8}{59.3}
& \judgetriple{+0.17}{+0.23}{+0.18}
& \judgetriple{+\phantom{0}4.1}{+15.9}{+11.3}
& \judgetriple{+\phantom{0}6.8}{+12.5}{+\phantom{0}8.4} \\
CFRAG
& \judgetriple{61.2}{67.4}{68.4}
& \judgetriple{+0.66}{+0.42}{+0.25}
& \judgetriple{+28.9}{+21.6}{+10.4}
& \judgetriple{+15.7}{+\phantom{0}8.3}{+12.5} \\
ClusterRAG
& \judgetriple{87.1}{82.8}{78.2}
& \judgetriple{+0.82}{+0.74}{+0.59}
& \judgetriple{+31.6}{+36.3}{+24.6}
& \judgetriple{+21.6}{+19.6}{+10.9} \\
Conditional spherical mixture
& \judgetriple{62.4}{68.9}{62.3}
& \judgetriple{+0.34}{+0.38}{+0.21}
& \judgetriple{+13.7}{+19.0}{+13.3}
& \judgetriple{+13.9}{+15.2}{+13.5} \\
\midrule
\multicolumn{5}{@{}l}{\textit{Dataset: MicroLens-100K}} \\
Task-only
& \judgetriple{98.7}{95.3}{94.5}
& \judgetriple{+1.37}{+1.26}{+1.13}
& \judgetriple{+49.5}{+43.2}{+49.6}
& \judgetriple{+43.2}{+40.7}{+44.0} \\
Full-history
& \judgetriple{82.9}{82.7}{80.9}
& \judgetriple{+1.17}{+1.00}{+0.75}
& \judgetriple{+46.7}{+41.0}{+40.6}
& \judgetriple{+43.2}{+39.4}{+36.3} \\
LaMP-IPA
& \judgetriple{78.0}{77.0}{82.4}
& \judgetriple{+1.05}{+0.92}{+0.65}
& \judgetriple{+41.3}{+36.8}{+34.5}
& \judgetriple{+37.8}{+36.4}{+28.1} \\
PPlug
& \judgetriple{53.3}{62.8}{64.5}
& \judgetriple{+0.32}{+0.36}{+0.19}
& \judgetriple{+15.8}{+13.9}{+13.5}
& \judgetriple{+18.9}{+14.0}{+11.5} \\
CFRAG
& \judgetriple{73.0}{82.0}{86.7}
& \judgetriple{+1.22}{+1.00}{+0.82}
& \judgetriple{+45.2}{+39.8}{+43.8}
& \judgetriple{+38.8}{+38.6}{+39.0} \\
ClusterRAG
& \judgetriple{71.2}{79.6}{79.3}
& \judgetriple{+1.17}{+1.05}{+0.84}
& \judgetriple{+45.8}{+39.3}{+41.0}
& \judgetriple{+41.9}{+36.9}{+35.8} \\
Conditional spherical mixture
& \judgetriple{57.4}{65.2}{66.8}
& \judgetriple{+0.56}{+0.60}{+0.33}
& \judgetriple{+27.1}{+23.9}{+22.5}
& \judgetriple{+28.5}{+23.6}{+25.8} \\
\bottomrule
\end{tabular*}
\caption{\textbf{Set-level LLM evaluation.}
Each cell reports scores from \textbf{GLM-5.3-Flash} (left), \textbf{Gemma~4~31B} (center), and \textbf{Qwen3.8-27B} (right).
Metric definitions follow Table~\ref{tab:llm_judge_results}.}
\label{tab:judge_glm_gemma_qwen}
\end{table*}

\section{Evaluation with Independent Embedding Models}
\label{app:independent_embedding_evaluation}

Tables~\ref{tab:independent_embedding_bge_m3} and~\ref{tab:independent_embedding_qwen3} report scores for the same captions re-encoded with BGE-M3 and Qwen3-Embedding-8B, respectively. Across both encoders and datasets, our model improves FMC over PPlug by 5.6--11.7 percentage points and achieves lower $\mathrm{MMD}^{2}$-U in all four comparisons.

\begin{table*}[tp]
\centering
\fontsize{10pt}{12pt}\selectfont
\setlength{\tabcolsep}{2pt}
\renewcommand{\arraystretch}{1.07}

\begin{tabular*}{\linewidth}{@{\extracolsep{\fill}}lcccccc@{}}
\toprule
Method
& HN
& TB $\uparrow$
& Cov. $\downarrow$
& FMC $\uparrow$
& ES $\downarrow$
& $\mathrm{MMD}^{2}$-U $\downarrow$ \\
\midrule

\multicolumn{7}{@{}l}{\textit{Dataset: RecIF}} \\
Task-only~\citep{qwen2026qwen35} & 0.608 & 0.565 & 0.969 & 0.001 & 0.640 & 0.251 \\
Full-history~\citep{qwen2026qwen35} & 0.735 & 0.679 & 0.820 & 0.167 & 0.525 & 0.098 \\
LaMP-IPA~\citep{salemi2024lamp} & 0.766 & 0.679 & 0.818 & 0.203 & 0.542 & 0.117 \\
PPlug~\citep{liu2025pplug} & 0.776 & 0.721 & 0.757 & 0.385 & 0.474 & 0.033 \\
CFRAG~\citep{shi2025cfrag} & 0.815 & 0.685 & 0.810 & 0.221 & 0.539 & 0.116 \\
ClusterRAG~\citep{nkhata2026clusterrag} & 0.771 & 0.674 & 0.825 & 0.187 & 0.575 & 0.151 \\
Conditional spherical mixture & 0.755 & 0.717 & 0.765 & 0.341 & 0.487 & 0.019 \\

{\textbf{Ours}}
& 0.752
& \textbf{0.747}
& \textbf{0.709}
& \textbf{0.459}
& \textbf{0.451}
& {\textbf{0.012}} \\

\midrule

\multicolumn{7}{@{}l}{\textit{Dataset: MicroLens-100K}} \\
Task-only~\citep{qwen2026qwen35} & 0.555 & 0.589 & 0.940 & 0.000 & 0.608 & 0.249 \\
Full-history~\citep{qwen2026qwen35} & 0.697 & 0.682 & 0.817 & 0.094 & 0.534 & 0.147 \\
LaMP-IPA~\citep{salemi2024lamp} & 0.699 & 0.681 & 0.817 & 0.086 & 0.535 & 0.148 \\
PPlug~\citep{liu2025pplug} & 0.726 & 0.773 & 0.679 & 0.452 & 0.447 & 0.032 \\
CFRAG~\citep{shi2025cfrag} & 0.741 & 0.638 & 0.875 & 0.040 & 0.620 & 0.256 \\
ClusterRAG~\citep{nkhata2026clusterrag} & 0.737 & 0.690 & 0.804 & 0.138 & 0.551 & 0.166 \\
Conditional spherical mixture & 0.726 & 0.761 & 0.698 & 0.370 & 0.437 & 0.020 \\

{\textbf{Ours}}
& 0.716
& \textbf{0.800}
& \textbf{0.641}
& \textbf{0.563}
& \textbf{0.421}
& {\textbf{0.011}} \\

\bottomrule
\end{tabular*}
\caption{\textbf{Quantitative evaluation using BGE-M3 embeddings.}
We report available results on RecIF and MicroLens-100K in the representation
space of BGE-M3. Metric definitions follow
Table~\ref{tab:main_results}. Values are rounded to three decimal places.
$\uparrow$ indicates higher is better, and $\downarrow$ indicates lower
is better. HN is a diagnostic metric with no preferred direction.
The best result for each directional metric is shown in bold.}
\label{tab:independent_embedding_bge_m3}
\end{table*}

\begin{table*}[tp]
\centering
\fontsize{10pt}{12pt}\selectfont
\setlength{\tabcolsep}{2pt}
\renewcommand{\arraystretch}{1.07}

\begin{tabular*}{\linewidth}{@{\extracolsep{\fill}}lcccccc@{}}
\toprule
Method
& HN
& TB $\uparrow$
& Cov. $\downarrow$
& FMC $\uparrow$
& ES $\downarrow$
& $\mathrm{MMD}^{2}$-U $\downarrow$ \\
\midrule

\multicolumn{7}{@{}l}{\textit{Dataset: RecIF}} \\
Task-only~\citep{qwen2026qwen35} & 0.362 & 0.288 & 1.278 & 0.000 & 0.842 & 0.323 \\
Full-history~\citep{qwen2026qwen35} & 0.549 & 0.459 & 1.090 & 0.134 & 0.694 & 0.158 \\
LaMP-IPA~\citep{salemi2024lamp} & 0.595 & 0.462 & 1.085 & 0.166 & 0.717 & 0.177 \\
PPlug~\citep{liu2025pplug} & 0.626 & 0.556 & 0.976 & 0.399 & 0.585 & 0.036 \\
CFRAG~\citep{shi2025cfrag} & 0.670 & 0.485 & 1.060 & 0.214 & 0.692 & 0.154 \\
ClusterRAG~\citep{nkhata2026clusterrag} & 0.592 & 0.445 & 1.105 & 0.136 & 0.764 & 0.219 \\
Conditional spherical mixture & 0.611 & 0.554 & 0.981 & 0.355 & 0.602 & 0.023 \\

{\textbf{Ours}}
& 0.597
& \textbf{0.578}
& \textbf{0.931}
& \textbf{0.455}
& \textbf{0.552}
& {\textbf{0.020}} \\

\midrule

\multicolumn{7}{@{}l}{\textit{Dataset: MicroLens-100K}} \\
Task-only~\citep{qwen2026qwen35} & 0.311 & 0.332 & 1.231 & 0.004 & 0.801 & 0.312 \\
Full-history~\citep{qwen2026qwen35} & 0.517 & 0.476 & 1.071 & 0.051 & 0.689 & 0.189 \\
LaMP-IPA~\citep{salemi2024lamp} & 0.521 & 0.480 & 1.066 & 0.046 & 0.688 & 0.187 \\
PPlug~\citep{liu2025pplug} & 0.592 & 0.656 & 0.848 & 0.473 & 0.546 & 0.032 \\
CFRAG~\citep{shi2025cfrag} & 0.658 & 0.496 & 1.048 & 0.059 & 0.734 & 0.228 \\
ClusterRAG~\citep{nkhata2026clusterrag} & 0.578 & 0.488 & 1.055 & 0.091 & 0.708 & 0.206 \\
Conditional spherical mixture & 0.579 & 0.629 & 0.884 & 0.338 & 0.536 & 0.022 \\

{\textbf{Ours}}
& 0.573
& \textbf{0.683}
& \textbf{0.810}
& \textbf{0.590}
& \textbf{0.517}
& {\textbf{0.011}} \\

\bottomrule
\end{tabular*}
\caption{\textbf{Quantitative evaluation using Qwen3-Embedding-8B embeddings.}
We report available results on RecIF and MicroLens-100K in the representation
space of Qwen3-Embedding-8B. Metric definitions follow
Table~\ref{tab:main_results}. Values are rounded to three decimal places.
$\uparrow$ indicates higher is better, and $\downarrow$ indicates lower
is better. HN is a diagnostic metric with no preferred direction.
The best result for each directional metric is shown in bold.}
\label{tab:independent_embedding_qwen3}
\end{table*}

\section{Effect of Visible History Length}
\label{app:history_length}

Table~\ref{tab:history_length} reports all six metrics for the RecIF subset in Figure~\ref{fig:history_length}. We compare the methods at each history length within this subset, which differs from the full sample in Table~\ref{tab:main_results}.

The two metrics in Figure~\ref{fig:history_length} respond differently to additional history. Our energy score decreases at every step, from 0.484 to 0.478. FMC falls slightly from 0.658 to 0.653 as the history grows from 8 to 16 interactions, then rises to 0.700 at 128. Even at 16 interactions, our model covers 4.1 percentage points more held-out modes than PPlug.

At eight interactions, our model achieves a higher target-best score than PPlug (0.739 vs.\ 0.719) and a lower $\mathrm{MMD}^{2}$-U (0.0027 vs.\ 0.0048). The same ordering holds across all five lengths. Coverage distance also decreases for both methods as more history becomes visible.

History-nearest increases with history length for both methods. A longer history offers more candidates for a nearest match, so we interpret this metric only within each length.

\section{Human Evaluation Protocol}
\label{app:human_protocol}

\paragraph{Setup.}
We randomly sample 50 users per dataset from the Q1 comparison with PPlug (Table~\ref{tab:llm_judge_results}). Three annotators independently review the full visible history, all held-out targets, and two anonymous sets of 64 captions. Each summary expands to reveal the original text. We shuffle captions within each set, retain duplicates, and randomize A/B labels for each user and annotator, keeping them fixed across questions.

\paragraph{Instructions.}
Use held-out interactions as primary evidence and history as context. Weigh all captions equally. Choose A or B for each question.

\begin{enumerate}[leftmargin=1.4em,itemsep=2pt,topsep=3pt,parsep=0pt]
    \item \textbf{Overall preference.} Which set better fits the user's interests overall, considering relevance, breadth, topic frequency, and caption quality?
    \item \textbf{Interest coverage.} Which set covers more distinct interests supported by the interactions?
    \item \textbf{Probability allocation.} In which set do topic frequencies better reflect the relative importance of the user's interests?
\end{enumerate}

\paragraph{Scoring.}
For the same users and caption sets, we match the three questions to the five judges' Q1 fields \texttt{overall}, \texttt{coverage}, and \texttt{frequency}, respectively. We map A/B labels back to methods and count at most one vote per judge per question. For each question in Table~\ref{tab:human_evaluation}, we compute all three metrics over users with majorities in both panels (at least two of three human votes and three of five LLM votes). Agreement counts matches favoring either method.

\end{document}